\documentclass{article}
\usepackage[T1]{fontenc}
\usepackage{iclr2027_conference,times}
\usepackage{amsmath,amssymb,booktabs,graphicx,bbm}
\usepackage{wrapfig}
\usepackage{tcolorbox}
\usepackage{titletoc}
\usepackage{hyperref,url}
\usepackage{xcolor}

\let\OriginalIncludeGraphics\includegraphics
\renewcommand{\includegraphics}[2][]{%
  \IfFileExists{#2}{%
    \OriginalIncludeGraphics[#1]{#2}%
  }{%
    \fbox{\parbox[c][15mm][c]{0.40\linewidth}{\centering\small
      Figure pending\\Image file not uploaded}}%
  }%
}

\newcommand{\newfigcaption}[2]{\caption{#1}\label{#2}}
\newcommand{\newtabcaption}[2]{\caption{#1}\label{#2}}

\title{A Wrong Turn in Addition:\\ Generation, Routing, and Correction\\ of Arithmetic Errors in LLMs}
\author{
Liuyuan Wen$^{1}$\thanks{Equal contribution.}\quad
Haotian Zhang$^{1}$\footnotemark[1]\quad
Wenya Wang$^{2}$\quad
Wenbin Li$^{1}$\thanks{Correspondence to: \texttt{\{liwenbin\}@nju.edu.cn}.}\quad
Yang Gao$^{1}$\\
$^{1}$ Nanjing University, China\\
$^{2}$ Nanyang Technological University, Singapore\\
\texttt{\{lywen,zhanght\}@smail.nju.edu.cn}\quad
\texttt{wangwy@ntu.edu.sg}\\
\texttt{\{liwenbin,gaoy\}@nju.edu.cn}
}

\iclrfinalcopy

\begin{document}
\maketitle
\lhead{Published as a conference paper at ICLR 2027}

\begin{abstract}
Despite rapid progress in mathematical reasoning, large language models remain surprisingly brittle on elementary arithmetic.
We ask how a local arithmetic error becomes a persistent autoregressive trajectory, and whether evidence of that error survives after the model has committed to it.
Using matched digit-preserved carry counterfactuals and causal interventions, we decompose multi-operand addition errors into generation, read-back routing, and downstream compatibility.
Natural off-by-one carry errors are characterized by weakened carry-sensitive influence, while the emitted digit subsequently selects between local lower- and higher-carry continuation routes through a localized query--key interaction.
Crucially, error propagation and error representation coexist: the model can continue along a wrong route while downstream states remain sensitive to whether the read-back digit is arithmetically compatible with its context.
This delayed compatibility signal is visible in next-token behavior, entropy, and representation geometry, and enables a training-free mechanism-guided correction method that substantially improves exact-answer accuracy and outperforms most training-required baselines.\footnote{Code at \url{https://github.com/RL-MIND/Wrong-Turn-in-Addition}}
\end{abstract}

\section{Introduction}
\label{sec:motivation}

Frontier reasoning models now achieve gold-medal-level performance at the International Mathematical Olympiad and have begun solving research-level open mathematical problems~\citep{luong2025towards,feng2026towards}.
Yet exact arithmetic remains unexpectedly brittle: even frontier models can fail on ordinary multi-digit addition, with accuracy degrading as operands grow longer and many failures traceable to carry handling or digit alignment~\citep{bie2026ai,yan2025large}. This contrast makes addition a useful microscope for studying computation inside LLMs: the algorithm is elementary and its intermediate variables are explicit, but the model must realize them through distributed autoregressive representations rather than an external calculator.

Recent work has begun to uncover how LLMs perform arithmetic internally. Mechanistic studies have reverse-engineered arithmetic algorithms in small Transformers~\citep{nanda2023grokking,quirke2024addition}, while analyses of pretrained LLMs recover structured numerical and error-related representations~\citep{zhou2024pre,sun2025probing,wen2026shape}. Carry handling has also been linked to limited lookahead in multi-operand addition~\citep{baeumel2025lookahead} and to geometric structure underlying modulo-10 off-by-one digit errors~\citep{wen2026shape}. These findings establish carry processing as a central source of arithmetic failure, but leave its causal dynamics unresolved: \emph{how does a carry mistake arise at the current position, and how does the emitted wrong digit subsequently alter the computation of the next one?}

\begin{figure}[t]
\centering
\vspace{-0.5em}
\includegraphics[width=0.9\linewidth]{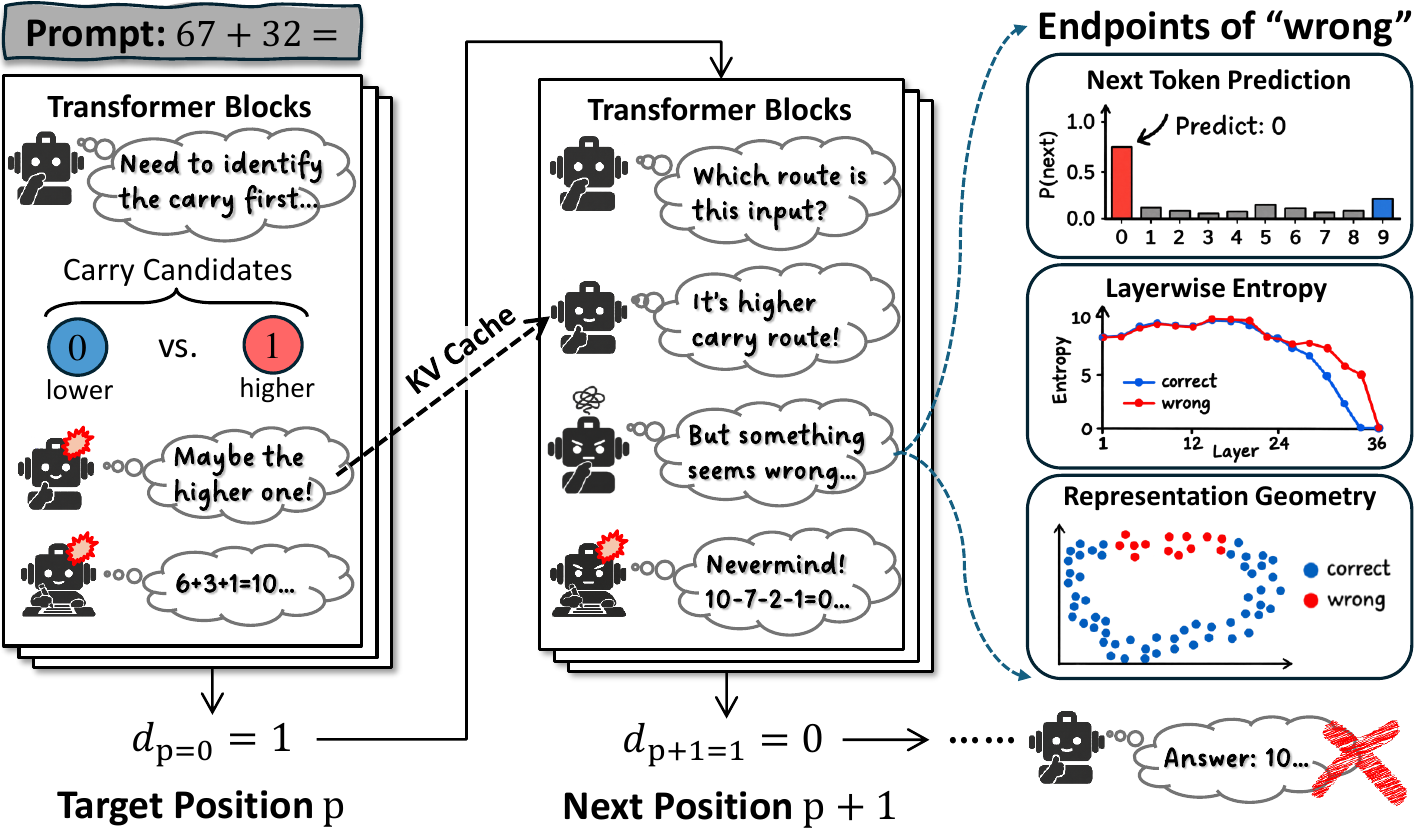}
\caption{\textbf{Illustration of a two-stage wrong turn in addition.}
(\textbf{Left}) When asked \(67+32=99\), the model must first resolve competing carry hypotheses when predicting the answer. At target position $p=0$, the model evaluates competing carry hypotheses. An erroneous preference for the higher carry yields the wrong digit $d_p=1$.
(\textbf{Middle}) Once emitted and read back, this digit acts as a query that interacts with the cached target position key. This $Q\!\cdot\!K$ routing locks the subsequent computation into an incorrect carry-conditioned path $d_{p+1}=0$.
(\textbf{Right}) Although the model continues this wrong route, its arithmetic incompatibility with the true context remains visible in downstream endpoints, reflected in skewed next-token predictions, elevated late-layer entropy, and shifted geometry of the final-layer hidden states.
See Appendix~\ref{app:downstream} for details.
}
\label{fig:overview}
\vspace{-1em}
\end{figure}

Figure~\ref{fig:overview} summarizes the perspective we take. An addition error unfolds in two stages. At the target position $p$, the model selects among nearby digit outcomes associated with different carry possibilities and may choose the wrong one. Once generated, that digit is fed back into the model---or \emph{read back}---as part of the prefix for position $p+1$, where it can redirect the computation of the next digit. We trace the first wrong digit in a naturally generated answer and ask three questions: why the wrong carry-related alternative is selected at $p$; how feeding that digit back changes the computation at $p+1$; and whether later states still distinguish the resulting continuation from one consistent with the arithmetic. 
We answer these questions using matched counterfactuals that vary the carry-producing context or the fed-back digit while preserving the relevant answer trajectory.


Using a Qwen3 model as the primary system, we find a concrete mechanism across these two stages. At the first stage, carry-related computation has a weaker effect on the target-digit decision in natural error cases than in correct cases, and intervening on this computation can reverse or induce the corresponding digit choice.
At the second stage, once the selected digit is read back, two late attention heads route it toward locally lower- or higher-carry continuations, with localized $Q_{p+1}\!\cdot\!K_p$ interactions accounting for most of its effect on the next prediction.
Thus, a carry mistake is not merely an incorrect output token; after read-back, it redirects the continuation along which subsequent arithmetic proceeds\footnote{Across additional Transformer and Gated DeltaNet models, this same computational pattern recurs through architecture-specific mechanisms (see Appendix~\ref{app:other_models}).}.


Crucially, following a carry-conditioned route does not erase whether the read-back digit fits the preceding arithmetic. In our matched cases, the same digit produces different downstream states when it is wrong in the original context versus correct in the counterfactual context. This difference appears in next-token margins, late-layer entropy, and representation geometry. Thus, a wrong digit can still redirect the next computation, while later states retain evidence that it did not fit the arithmetic---a delayed signal that can be used for correction.


Finally, we derive a training-free inference-time correction method building upon the identified mechanism. The lower- and higher-carry routes propose two candidates, whose next-pass uncertainty determines which branch to continue. This method substantially improves answer accuracy and outperforms most training-required baselines.

In summary, the main contributions of this work are:
\begin{itemize}
    \item We identify weakened carry-sensitive influence at the target position and uncover how the emitted digit subsequently routes continuation through lower-/higher-carry QK interactions in Transformers and recurrent writes in Gated DeltaNet models.
    \item We show that route commitment does not erase arithmetic structure: downstream states retain compatibility-sensitive signals in next-token behavior, late-layer entropy, and representation geometry.
    \item We translate these mechanisms into a training-free inference-time correction method that substantially improves answer accuracy and outperforms most training-required baselines.
\end{itemize}

\section{Preliminaries and Data Construction}
\label{sec:prelim}

\subsection{Autoregressive Multi-Operand Addition}
\label{sec:addition_convention}

Generally, we consider the addition of $n$ integers $A_0,\ldots,A_{n-1}$. Let $a_{i,k}\in\{0,\ldots,9\}$ denote the digit of $A_i$ at decimal significance $10^k$, with $k=0$ corresponding to the units place. 
If the generated answer contains $P$ digit positions, we index them from left to right by $p\in\{0,\ldots,P-1\}$, with $p=0$ denoting the first generated digit. Position $p$ corresponds to decimal significance $k=P-1-p$.

At position $p$, we define the raw column sum (position-wise sum) and ground-truth digit as
\begin{equation}
r_p=\sum_{i=0}^{n-1}a_{i,P-1-p},
\qquad
d_p^{\mathrm{GT}}=(r_p+c_p)\pmod{10},
\label{eq:addition_state}
\end{equation}
where $c_p$ is the incoming carry propagated from less significant positions. 
Our main experiments employ Qwen3-4B-Instruct-2507~\citep{yang2025qwen3} on the addition of three ten-digit integers (Figure~\ref{fig:caseconstruction}), for which $c_p\in\{0,1,2\}$. We focus on answer position $p=1$ in the main text, where natural first errors are sufficiently frequent for controlled mechanistic analysis.\footnote{Further evaluations on other positions and models are included in Appendices~\ref{app:position_generalization} and~\ref{app:other_models}.}

We write $h_p^{(L)}$ for the layer-$L$ residual state used to predict $d_p$. Once $d_p$ is emitted, it is appended to the prefix and read back by the model, producing $h_{p+1}^{(L)}$ for the prediction of $d_{p+1}$. We therefore distinguish the \emph{target position} $p$, where the current digit is generated, from the \emph{next position} $p+1$, where that digit has become part of the input context for subsequent inference. A \emph{natural first error} at $p$ has a correct generated prefix $d_{<p}=d_{<p}^{\mathrm{GT}}$ but an incorrect prediction $d_p=d_p^{W}\neq d_p^{\mathrm{GT}}$, where the superscript $W$ means \emph{wrong}. 

Here, we focus on \emph{off-by-one errors}, the dominant class of addition errors. We define them by
$d_p^W= d_p^{\mathrm{GT}}\pm1$\footnote{Digit arithmetic is modulo \(10\) throughout this paper unless stated otherwise.}, where $0$ and $9$ are also one step apart. 
Following~\citet{wen2026shape}, we let \(c_p^{W}\in\{0,1,2\}\) denote the alternative carry hypothesis satisfying
\(d_p^{W}=(r_p+c_p^{W})\pmod{10}\).
We call \(c_p^{W}=c_p+1\) an \emph{over-carry} error and \(c_p^{W}=c_p-1\) an \emph{under-carry} error.


\subsection{Matched Counterfactual Setup}
\label{sec:matched_cases}
\begin{wrapfigure}{r}{0.5\linewidth}
\vspace{-3.5em}
\centering
\includegraphics[width=\linewidth]{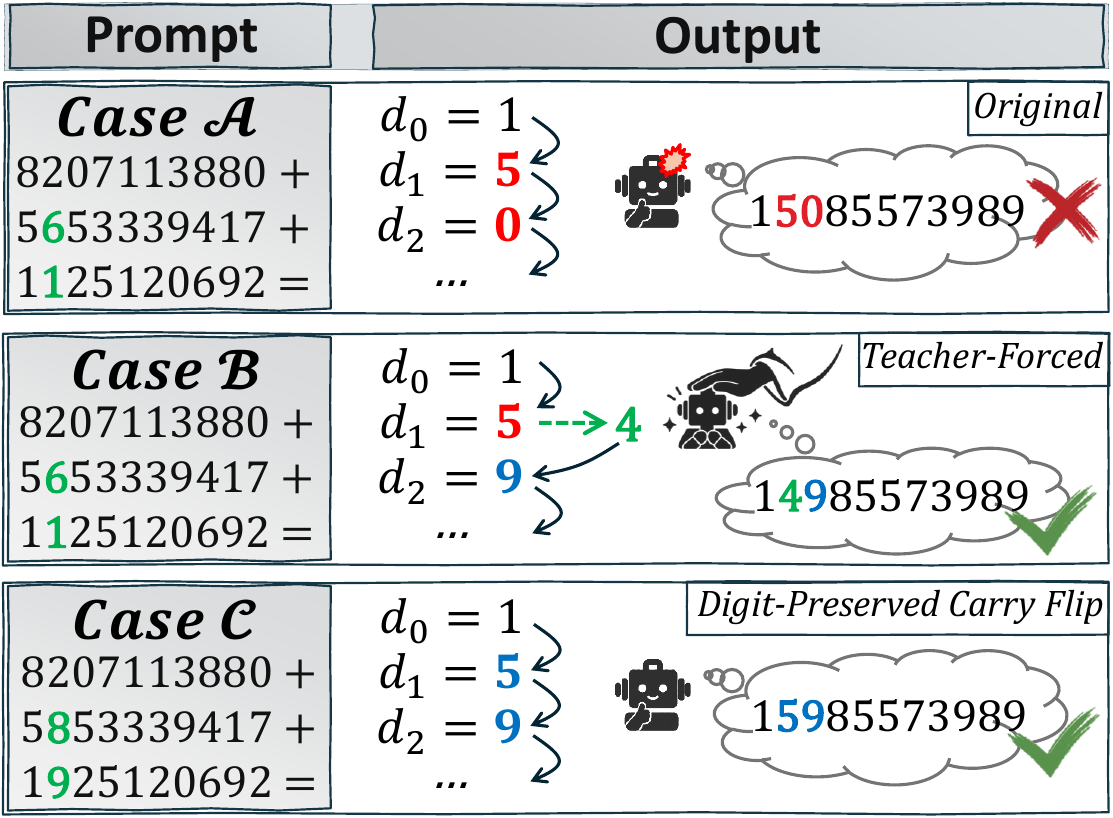}
\vspace{-2em}
\caption{\textbf{Matched Case \(\mathcal{A}/\mathcal{B}/\mathcal{C}\) construction.} 
\(\mathcal{A}\) is the natural first-error trajectory. \(\mathcal{A}\leftrightarrow\mathcal{B}\) holds the prompt fixed and changes only the read-back target digit by teacher-forcing the ground truth, whereas \(\mathcal{A}\leftrightarrow\mathcal{C}\) preserves the read-back digit and changes its arithmetic context through a digit-preserved carry flip. All three cases share the preceding answer prefix and the same next ground-truth digit. 
Green marks externally imposed edits, while red and blue denote model-generated tokens.
}
\label{fig:caseconstruction}
\vspace{-2.5em}
\end{wrapfigure}

Starting from an original problem $X$ with an off-by-one first error as defined above, we construct three matched cases as illustrated in Figure~\ref{fig:caseconstruction}. Case $\mathcal{A}$ is the original trajectory, where the model naturally emits $d_p^{W}$. Case $\mathcal{B}$ keeps $X$ unchanged but teacher-forces the ground-truth digit $d_p^{\mathrm{GT}}$, changing only the digit that is read back at the next position $p+1$.

For Case $\mathcal{C}$, we construct a new problem $X'$ by modifying lower-significance operands so that the carry into position $p$ changes while the target raw sum is preserved. We require
\begin{equation}
d_p^{\prime\mathrm{GT}}=d_p^{W}=d_p^{\mathrm{GT}}\pm1\pmod{10},
\qquad
d_j^{\prime\mathrm{GT}}=d_j^{\mathrm{GT}}\ \ (j\neq p),
\qquad
d_{\leq p}'=d_{\leq p}^{\prime\mathrm{GT}}.
\label{eq:digit_preserved_flip}
\end{equation}
Thus, the original wrong digit becomes the correct digit of $X'$, all other ground-truth answer digits are unchanged, and the model naturally generates the correct trajectory through position $p$ on $X'$.

The two contrasts serve different purposes. $\mathcal{A}\leftrightarrow\mathcal{B}$ asks how changing only the read-back digit affects the next computation while keeping the arithmetic problem fixed. $\mathcal{A}\leftrightarrow\mathcal{C}$ asks whether the same read-back digit is processed differently when the surrounding arithmetic context changes so that the digit becomes correct rather than incorrect. Thus, $\mathcal{A}/\mathcal{B}$ tests the effect of digit identity, whereas $\mathcal{A}/\mathcal{C}$ tests the effect of context. All three cases share the same ground-truth continuation after position $p$, allowing their downstream behavior to be compared directly.


\subsection{Dataset Construction}
\label{sec:data}
Let $\mathcal T=\{0\!\rightarrow\!1,\;1\!\rightarrow\!0,\;1\!\rightarrow\!2,\;2\!\rightarrow\!1\}$ denote the four admissible off-by-one carry transitions, where $a\!\rightarrow\!b$ means that the ground-truth incoming carry is $c_p=a$ while the alternative digit corresponds to carry hypothesis $b$.

For each analyzed position $p$, we construct two balanced datasets. The \emph{first-error dataset}
\[
\mathcal D_p^{\mathrm{FE}}
=
\bigcup_{(a\rightarrow b)\in\mathcal T}
\mathcal D_{p,a\rightarrow b}^{\mathrm{FE}}
\]
contains 200 natural first-error problems $X^{\mathrm{FE}}$ per transition (800 in total), with $c_p=a$ and $c_p^{W}=b$. 
For each $X^{\mathrm{FE}}$, we construct its digit-preserved carry-flip problem $X^{\prime\mathrm{FE}}$ as in Section~\ref{sec:matched_cases}, yielding Cases $\mathcal{A}/\mathcal{B}/\mathcal{C}$.

The \emph{correct-control dataset}
\[
\mathcal D_p^{\mathrm{CC}}
=
\bigcup_{(a\rightarrow b)\in\mathcal T}
\mathcal D_{p,a\rightarrow b}^{\mathrm{CC}}
\]
contains 200 matched pairs $(X^{\mathrm{CC}},X^{\prime\mathrm{CC}})$ per transition, where the model naturally generates both problems correctly through position $p$. The pair undergoes the same carry-flip construction, changing the incoming carry from $c_p=a$ in $X^{\mathrm{CC}}$ to $c_p'=b$ in $X^{\prime\mathrm{CC}}$.
We sample 200 pairs for $0\!\rightarrow\!1$ and $2\!\rightarrow\!1$, and split the 400 $c_p=1$ controls evenly into 200 $1\!\rightarrow\!0$ and 200 $1\!\rightarrow\!2$ pairs. Details appear in Appendix~\ref{app:data_construction}.

\section{How Errors Are Generated}
\label{sec:generation}

Natural first errors in addition are overwhelmingly off-by-one: in our screened cohort at $p=1$, 254 of 278 errors (91.37\%) differ from the ground-truth digit by one (see Appendix~\ref{app:error_screening}). 
What computation fails when the model makes such an error? As a one-step change in incoming carry induces exactly this shift at fixed raw sum $r_p$, we first examine carry-sensitive computation at the target position.

\paragraph{Counterfactual activation patching.}
We first ask how strongly a carry-changing counterfactual can alter the target-digit decision. Throughout the paper, $\mathcal X\!\leftarrow\!\mathcal Y$ denotes activation patching from donor branch $\mathcal Y$ into recipient branch $\mathcal X$, followed by downstream recomputation.

Let $z_q(d)$ denote the pre-softmax logit of digit $d$ at position $q$. At the target position, we define
\begin{equation}
\mathrm{Margin}_p
=
z_p(d_p^{\prime\mathrm{GT}})
-
z_p(d_p^{\mathrm{GT}}),
\qquad
\Delta\mathrm{Margin}_p^{\mathcal X\leftarrow\mathcal Y}
=
\mathrm{Margin}_p^{\mathcal X\leftarrow\mathcal Y}
-
\mathrm{Margin}_p^{\mathcal X}.
\label{eq:target_patch_margin}
\end{equation}
Thus, $\Delta\mathrm{Margin}_p$ measures the intervention-induced shift toward the carry-flipped answer.

\begin{figure}[t]
\centering
\vspace{-0.5em}
\includegraphics[width=\linewidth]{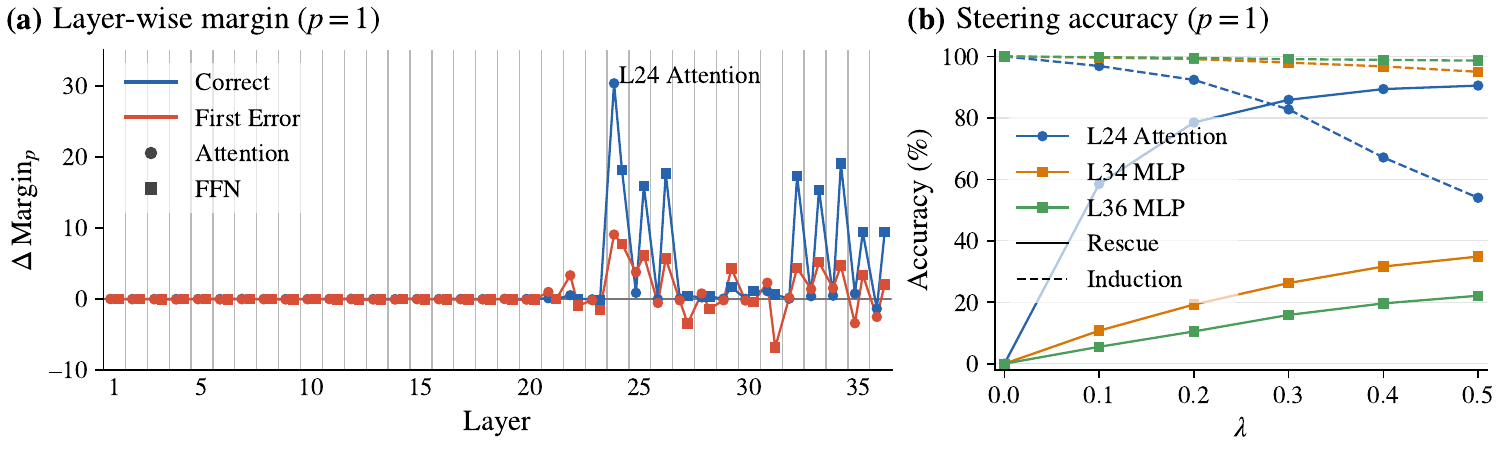}
\vspace{-2em}
\caption{\textbf{Carry-sensitive control of the target decision at $p=1$.}
(\textbf{a}) Carry-counterfactual patching elicits a weaker margin response on natural first errors than on correct controls, with the strongest effect at L24 attention.
(\textbf{b}) L24 attention also shows the strongest bidirectional steering effect, rescuing errors and inducing the corresponding errors on correct controls.}
\label{fig:claim1}
\vspace{-1em}
\end{figure}

We apply the scan to both $\mathcal D_p^{\mathrm{FE}}$ and $\mathcal D_p^{\mathrm{CC}}$. For first-error examples, we patch $\mathcal{A}\!\leftarrow\!\mathcal{C}$; for correct controls, we analogously patch $X^{\mathrm{CC}}\!\leftarrow\!X^{\prime\mathrm{CC}}$. In both cases, the donor is the matched carry-flipped counterpart of the original recipient. 
As Figure~\ref{fig:claim1} (a) shows, errors exhibit a substantially weaker $\Delta\mathrm{Margin}_p$ than correct controls. Scanning attention and FFN outputs across layers further localizes the strongest carry-sensitive effect to L24 attention.
Thus, natural first errors are distinguished not by the absence of a carry-sensitive pathway, but by its weaker influence on the target-digit decision.

\paragraph{Causal rescue and induction.}
We next test whether the carry-sensitive directions can causally control the target-digit decision. For each tested component, the steering direction is computed from the matched pair at that same component and then injected back into the original branch. For a first-error example, $x^{\mathrm{FE}}$ and ${x'}^{\mathrm{FE}}$ denote the activations of Case $\mathcal{A}$ and its matched Case $\mathcal{C}$; rescue modifies the Case $\mathcal{A}$ activation away from the carry-flipped state. For a correct-control pair, $x^{\mathrm{CC}}$ and ${x'}^{\mathrm{CC}}$ denote the activations on $X^{\mathrm{CC}}$ and $X^{\prime\mathrm{CC}}$; induction modifies the original $X^{\mathrm{CC}}$ activation toward its matched one-step carry-flipped counterpart:
\begin{equation}
x_{\mathrm{rescue}}^{\mathrm{FE}}=x^{\mathrm{FE}}+\lambda(x^{\mathrm{FE}}-{x'}^{\mathrm{FE}}),
\qquad
x_{\mathrm{induction}}^{\mathrm{CC}}=x^{\mathrm{CC}}+\lambda({x'}^{\mathrm{CC}}-x^{\mathrm{CC}}).
\label{eq:steering}
\end{equation}
After replacing the selected activation, we recompute the remaining forward pass and measure the original ground-truth digit accuracy. Figure~\ref{fig:claim1} (b) applies this intervention independently to L24 attention, L34 FFN, and L36 FFN. L24 attention shows the strongest bidirectional control: rescue raises accuracy on $\mathcal D_p^{\mathrm{FE}}$ from 0\% to 90.5\%, while induction lowers accuracy on $\mathcal D_p^{\mathrm{CC}}$ from 100\% to 54.0\% at $\lambda=0.5$. In contrast, steering the later L34/L36 FFNs yields substantially weaker rescue and little induction. 
Thus, we identify L24 attention as the strongest tested causal site through which the carry-sensitive direction controls the target decision.

{ 
\paragraph{Head-level carry representation.}
We further localize the carry-sensitive effect within L24 attention to three heads: H5, H29, and H30. Jointly steering these heads nearly reproduces the full L24 attention effect in both FE rescue and CC induction. Importantly, their summed residual contributions exhibit a structured organization by the three possible incoming carry values ($c_p\in\{0,1,2\}$), with clearer separation for correct donor states and erroneous states concentrated near adjacent-carry boundaries. These suggest that a small set of L24 heads jointly represents carry-related information and causally influences target-digit selection. Further analyses are provided in Appendix~\ref{app:l24_head_localization}.
\par}

\section{Errors Become Routes}
\label{sec:routing}

We next ask what happens after the wrong digit is emitted and read back. 
We show that the read-back digit does not merely perturb the next prediction, but selects between two carry-conditioned continuation routes.

\begin{wraptable}{r}{0.42\linewidth}
\vspace{-2.2em}
\centering
\small
\setlength{\tabcolsep}{4pt}
\caption{\textbf{Read-back effect at $p=1$.} Off-route digits are unsupported by either routing head.}
\vspace{0.5em}
\begin{tabular}{lcc}
\toprule
Read-back & Next Acc. & Recovered \\
\midrule
Natural wrong ($\mathcal{A}$) & 41.5\% & -- \\
GT digit ($\mathcal{B}$) & 98.38\% & 457/468 \\
Off-route digit & 89.63\% & 397/468 \\
\bottomrule
\end{tabular}
\label{tab:readback_behavior}
\vspace{-1em}
\end{wraptable}

\paragraph{Read-back digit controls the next prediction.}
We first ask whether the emitted target digit actively shapes the computation at the next position. 
Across 800 examples in $\mathcal D_{p=1}^{\mathrm{FE}}$, Case $\mathcal{A}$ predicts the next digit correctly in only 41.5\% of cases (468 incorrect samples), whereas reading back the ground-truth digit in Case $\mathcal{B}$ raises accuracy to 98.38\% (Table~\ref{tab:readback_behavior}).
Strikingly, replacing $d_p^W$ with an off-route digit sampled randomly from the eight digits excluding $\{d_p^{W},d_p^{\mathrm{GT}}\}$ still yields 89.63\% next-digit accuracy.
Thus, the failure in Case $\mathcal{A}$ is not simply a consequence of reading back an incorrect token. Instead, $d_p^{W}$ and $d_p^{\mathrm{GT}}$ appear to occupy privileged, structured continuation routes, motivating the hypothesis that they correspond to competing local carry hypotheses.

\begin{figure}[t]
\vspace{-1em}
\centering
\includegraphics[width=\linewidth]{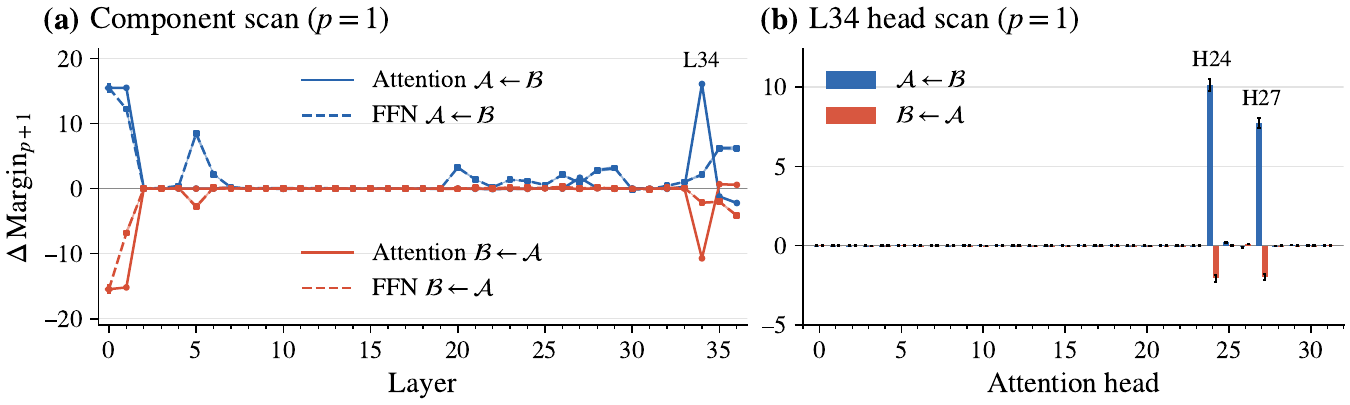}
\vspace{-2em}
\caption{
\textbf{Localization of read-back routing at $p=1$.}
Bidirectional activation patching through \textbf{(a)} component scan and \textbf{(b)} L34 head scan localizes the read-back routing pathway to L34H24 and L34H27.
}
\vspace{-1em}
\label{fig:routing_scan}
\end{figure}

\paragraph{Localizing the read-back pathway.}
We next localize how the read-back digit affects the computation at $p+1$. Since $\mathcal{A}$ and $\mathcal{B}$ share the same $d_{p+1}^{\mathrm{GT}}$, we define the next-position margin as
\begin{equation}
\mathrm{Margin}_{p+1}
=
z_{p+1}(d_{p+1}^{\mathrm{GT}})
-
\max_{d\in\{0,\ldots,9\},\,d\neq d_{p+1}^{\mathrm{GT}}}
z_{p+1}(d).
\label{eq:next_margin}
\end{equation}
A larger $\mathrm{Margin}_{p+1}$ means stronger preference for the correct next digit, whereas a smaller or negative margin indicates a weaker or incorrect continuation. 
We use the same patched-minus-recipient convention as in Eq.~\eqref{eq:target_patch_margin} to define $\Delta\mathrm{Margin}_{p+1}^{\mathcal X\leftarrow\mathcal Y}$. 
We scan both $\mathcal{A}\!\leftarrow\!\mathcal{B}$ and $\mathcal{B}\!\leftarrow\!\mathcal{A}$ directions on development triplets. 
The layerwise scan reveals a strong early read-in effect across the first two layers and a distinct late attention effect at L34 (Figure~\ref{fig:routing_scan}).
Head-wise pattern patching at L34 further localizes the effect to H24 and H27, motivating the target-edge analysis below\footnote{Notably, these two heads share the same KV group in Qwen3-4B-Instruct-2507, suggesting that they access a common cached context through distinct query-side routing.}.

\begin{wraptable}{r}{0.33\linewidth}
\vspace{-2.2em}
\centering
\small
\setlength{\tabcolsep}{4pt}
\caption{\textbf{Target-edge causal closure at $p=1$.}}
\vspace{0.5em}
\begin{tabular}{lc}
\toprule
Intervention & $\Delta\mathrm{Margin}_{p+1}^{\mathcal{A}\leftarrow\mathcal{B}}$ \\
\midrule
H24 edge & +9.74 logits \\
H27 edge & +7.58 logits \\
H24+H27 edges & +16.04 logits \\
H24+H27 full & +16.15 logits \\
L34 all-head full & +16.07 logits \\
\bottomrule
\end{tabular}
\label{tab:edge_closure}
\vspace{-2em}
\end{wraptable}

\paragraph{Causal closure at the target $Q\!\cdot\!K$ edge.}
We next test whether the L34H24/L34H27 routing effect is concentrated on the attention edge from $p+1$ to the cached $p$ state. For query head $h\in\{\mathrm{L34H24},\mathrm{L34H27}\}$, define its target-edge score
\begin{equation}
\ell_h
=
\frac{
\left\langle
Q_{p+1,h},
K_{p,h}
\right\rangle
}{
\sqrt{d_{\mathrm{head}}}
}.
\label{eq:target_edge}
\end{equation}

We compare five interventions of $\mathcal{A}\!\leftarrow\!\mathcal{B}$: replacing only $\ell_{H24}$, only $\ell_{H27}$, both scores jointly, the complete attention patterns of H24 and H27, or the full attention patterns of all L34 heads.
For the edge interventions, all other attention logits are left unchanged before the softmax and downstream recomputation. 
We report the resulting mean $\Delta\mathrm{Margin}_{p+1}^{\mathcal{A}\leftarrow\mathcal{B}}$ defined above.
As Table~\ref{tab:edge_closure} shows, patching both target edges nearly matches both full H24/H27 pattern replacement and full L34 attention replacement, indicating that almost all of the L34 routing effect is concentrated on these two $Q_{p+1}\!\cdot\!K_p$ interactions.

\paragraph{H24 and H27 route lower and higher carry hypotheses.}
We now ask which read-back digits preferentially activate H24 and H27.
For each example, we hold the preceding arithmetic context fixed and separately read back the three candidate digits $d\in\{d_p-1,d_p,d_p+1\}$.
For each candidate, we recompute the next-position query and measure its target-edge score
\begin{equation}
\ell_h(d)
=
\frac{
\left\langle
Q_{p+1,h}(d),
K_{p,h}
\right\rangle
}{
\sqrt{d_{\mathrm{head}}}
},
\qquad
d_h^\star
=
\arg\max_{d\in\{d_p-1,d_p,d_p+1\}}
\ell_h(d).
\label{eq:route_argmax}
\end{equation}
Thus, $d_h^\star$ is the read-back digit that most strongly activates head $h$ toward the cached $p$ state.

\begin{figure}[t]
\centering
\vspace{-0.5em}
\includegraphics[width=\linewidth]{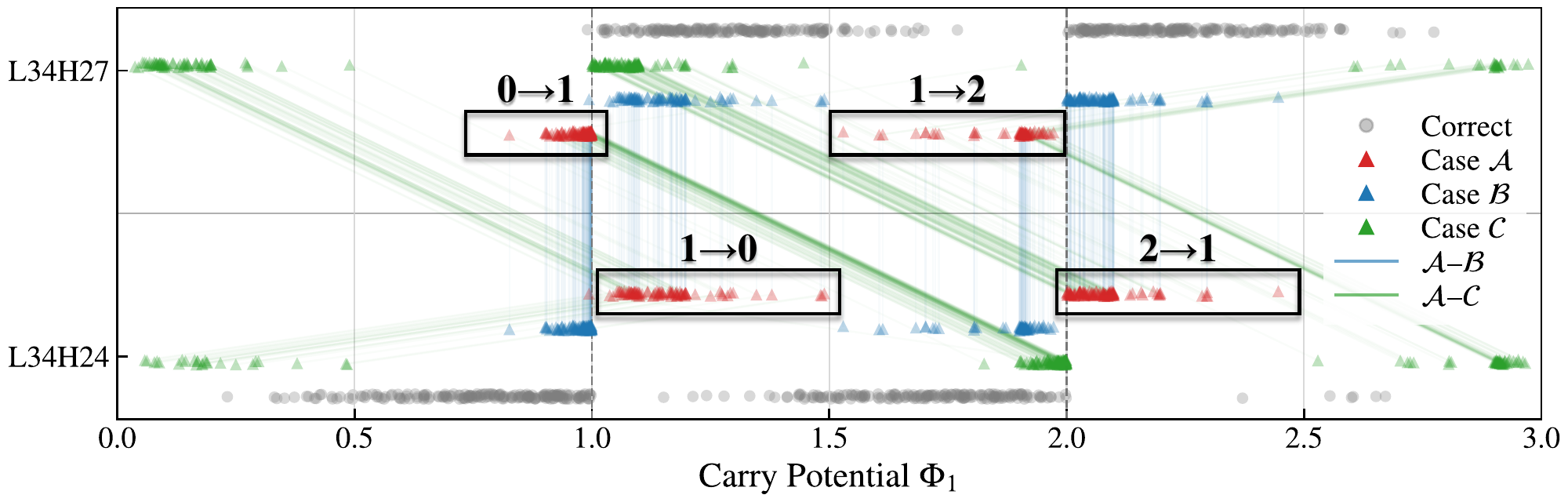}
\vspace{-2em}
\caption{
\textbf{Lower- and higher-carry routing at $p=1$.}
The horizontal axis shows carry potential $\Phi_1$. The vertical axis records the unique head whose local candidate argmax equals the supplied read-back digit. 
 {
Vertical offsets within each head category and slight jitter are used only for visualization.
}
Gray circles denote correct controls, while red, blue, and green triangles denote Cases $\mathcal{A}$, $\mathcal{B}$, and $\mathcal{C}$. Blue and green lines connect matched $\mathcal{A}/\mathcal{B}$ and $\mathcal{A}/\mathcal{C}$ pairs, respectively. Integer boundaries mark changes in the GT incoming carry. See Appendix~\ref{app:position_generalization} for additional analysis.
}
\label{fig:routing_heads}
\vspace{-1em}
\end{figure}

We plot this head assignment against the carry potential $\Phi_p$ introduced by~\citet{wen2026shape} $\Phi_p=\sum_{j=1}^{P-1-p}\frac{r_{p+j}}{10^j}$, whose integer boundaries determine the incoming carry $c_p=\lfloor\Phi_p\rfloor$. Figure~\ref{fig:routing_heads} therefore shows, for each supplied digit, which of H24 or H27 treats that digit as its locally preferred candidate under the current arithmetic context.

As shown, most errors cluster near the boundaries at $\Phi_p=1$ and $\Phi_p=2$, consistent with the concentration of off-by-one errors near carry transitions observed in~\citet{wen2026shape}. 
The joint distribution of correct controls and Case $\mathcal{A}$ gives the two heads a clear arithmetic interpretation. Immediately above an integer boundary $i$, the true carry is $c_p=i$ and the competing under-carry hypothesis is $i-1$. Correct controls therefore predominantly select H27, whereas Case $\mathcal{A}$ under-carry errors select H24. Immediately below the same boundary, the true carry is $i-1$ and the competing over-carry hypothesis is $i$; the assignments reverse, with correct controls on H24 and Case $\mathcal{A}$ errors on H27. Thus, H24 and H27 represent the lower and higher endpoints of the locally relevant carry pair, rather than fixed absolute carry values or fixed wrong/correct roles.
 {
In particular, when $c_p=1$, carry 1 acts as the higher alternative near $\Phi_p=1$ but the lower alternative near $\Phi_p=2$. We further validate this context-relative interpretation through continuous QK preferences and quantify routing consistency in Appendix~\ref{app:relative_carry}.
}

The matched connections further support this interpretation. Cases $\mathcal{A}$ and $\mathcal{B}$ share the same problem and therefore the same $\Phi_p$ (so their blue connectors are vertical). Replacing the wrong read-back digit with $d_p^{\mathrm{GT}}$ predominantly moves the assignment to the opposite carry head. Cases $\mathcal{A}$ and $\mathcal{C}$ instead preserve the read-back digit while flipping the carry-producing context, shifting $\Phi_p$ across an adjacent integer boundary (producing diagonal green connectors). Most $\mathcal{A}/\mathcal{C}$ pairs also switch heads despite sharing the same read-back digit, showing that H24/H27 encode context-relative lower/higher carry roles rather than fixed digit identities.

Together, these results show how an emitted digit becomes a continuation route: after read-back, its query selects between locally lower- and higher-carry alternatives encoded relative to the preceding arithmetic context. 
The same organization recurs in other model architectures (see Appendix~\ref{app:other_models}).

{ 
\paragraph{Connecting generation to read-back routing.}
The $\mathcal{A}/\mathcal{B}$ contrast shows that changing the read-back digit redirects subsequent computation (Table~\ref{tab:readback_behavior}). We ask whether L24 also affects the next step through cached context. We therefore apply the L24 rescue intervention (Eq.~\eqref{eq:steering}) to $\mathcal{A}$ but force the original wrong digit $d_p^W$ at read-back, defining $\mathcal{A}^{R,W}$. With the digit unchanged, next-position accuracy reaches 59.38\%, and the ground-truth margin improves from $-0.70$ to $+0.87$ logits (compared with $+14.71$ for $\mathcal{B}$). This reveals an additional, weaker cached-context pathway.

\begin{wraptable}{r}{0.35\linewidth}
\vspace{-2.2em}
\centering
\small
\setlength{\tabcolsep}{4pt}
\newtabcaption
{ 
\textbf{L24-induced cache effect at $p=1$.}}
{tab:generation_routing_link}
\vspace{0.5em}
\begin{tabular}{lc}
\toprule
Edge intervention & $\Delta\mathrm{Margin}_{p+1}$ \\
\midrule
$\mathcal{A}\leftarrow\mathcal{A}^{R,W}$ & $+1.16$ logits \\
$\mathcal{A}^{R,W}\leftarrow\mathcal{A}$ & $-0.53$ logits \\
\bottomrule
\end{tabular}
\vspace{-1em}
\end{wraptable}

To test whether L34 routing carries part of this effect, we exchange only the H24/H27 target QK scores between $\mathcal{A}$ and $\mathcal{A}^{R,W}$. All other attention logits and recipient-side values remain unchanged at the intervention point, isolating the contribution of these two target edges. The interventions shift the next-digit margin by $+1.16$ and $-0.53$ logits, respectively (Table~\ref{tab:generation_routing_link}). Yet the cache intervention changes categorical H24/H27 assignments in only about 1.5\% of cases, suggesting that routing strength can change without switching head identity. Thus, L24 influences subsequent computation through both the emitted digit and cached context.
\par}

\section{Arithmetic Compatibility}
\label{sec:compatibility}

The routing mechanism above explains how a local carry mistake becomes a persistent continuation, but not what arithmetic information remains after route commitment. Since even small Transformers can implement exact multi-digit addition circuits~\citep{quirke2024addition,cho2025arithmetic}, a local routing error need not erase arithmetic structure downstream. Indeed, a probe at $p+1$ distinguishes whether the read-back digit $d_p$ is correct more accurately than the analogous probe at $p$ (Appendix~\ref{app:correctness_probe}). We therefore ask whether downstream states still register arithmetic incompatibility after committing to a carry-conditioned route.

\begin{wrapfigure}{r}{0.6\linewidth}
\vspace{-2.0em}
\centering
\includegraphics[width=\linewidth]{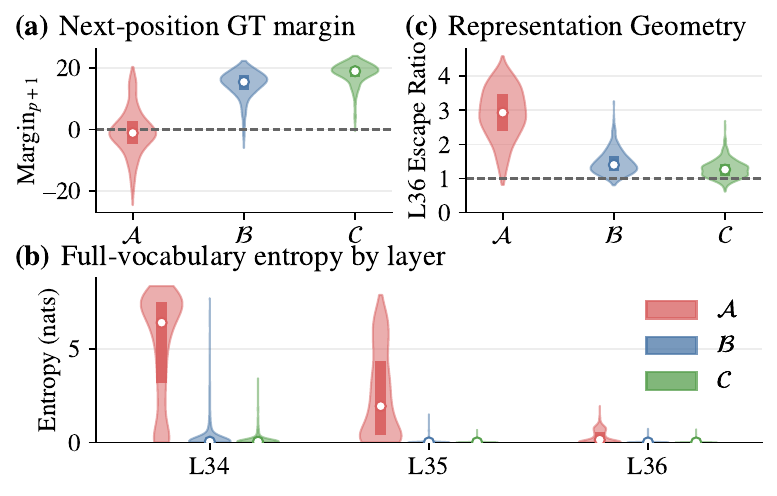}
\vspace{-2.2em}
\caption{\textbf{Downstream read-back endpoints at $p=1$.}
Distributions over matched $\mathcal{A}/\mathcal{B}/\mathcal{C}$ branches:
(\textbf{a}) next-digit GT margin,
(\textbf{b}) entropy at L34--L36, and
(\textbf{c}) L36 5-NN escape ratio (see Appendix~\ref{app:representation_geometry}) relative to correct states.
Dashed lines mark zero margin and unit escape ratio.}
\label{fig:endpoints}
\vspace{-2em}
\end{wrapfigure}

\paragraph{Wrong routes remain distinguishable downstream.}
Figure~\ref{fig:endpoints} shows that the incompatible branch $\mathcal{A}$ remains clearly separated from both compatible controls after read-back: $\mathcal{B}$ replaces $d_p^W$ with $d_p^{\mathrm{GT}}$, while $\mathcal{C}$ keeps the same digit but makes it compatible by changing the context. Using the same $\mathrm{Margin}_{p+1}$ defined in Eq.~\eqref{eq:next_margin}, $\mathcal{A}$ has a markedly lower next-position margin, markedly higher late-layer predictive entropy, and a larger geometric deviation than both $\mathcal{B}$ and $\mathcal{C}$. 
Thus, even after committing to a wrong route, the incompatible branch remains distinguishable from matched compatible branches in downstream endpoints.

\paragraph{Digit and context meet at the routing edge.}
We next find that this compatibility-sensitive distinction is also expressed through the same $Q_{p+1}\!\cdot\!K_p$ interaction that implements carry routing.
For each branch $\mathcal X$, let $Q_{p+1,h}^{\mathcal X}$ and $K_{p,h}^{\mathcal X}$ denote the query and cached key in Eq.~\eqref{eq:target_edge} for $h\in\{\mathrm{L34H24},\mathrm{L34H27}\}$. 
We denote $K_p^{\mathcal{A}}=K_p^{\mathcal{B}}=K_p^{\mathcal{A}/\mathcal{B}}$ as $\mathcal{A}$ and $\mathcal{B}$ share the same arithmetic context through position $p$. The three queries are elicited by the read-back digits $d_p^W$, $d_p^{\mathrm{GT}}$, and $d_p^W$ in Cases $\mathcal{A}$, $\mathcal{B}$, and $\mathcal{C}$, respectively. We form all six distinct query--key pairings and insert their H24+H27 target-edge scores into the same Case $\mathcal{A}$ recipient, leaving the remaining attention computation unchanged.

\begin{wraptable}{r}{0.3\linewidth}
\vspace{-2.2em}
\centering
\small
\setlength{\tabcolsep}{3pt}
\caption{\textbf{Query--key recombination at $p=1$.} Next-position margins for all L34 H24/H27 query--key pairings.}
\vspace{0.5em}
\renewcommand{\arraystretch}{1.25}
\begin{tabular}{@{}lcc@{}}
\toprule
$\mathrm{Margin}_{p+1}$ & $K_p^{\mathcal{A}/\mathcal{B}}$ & $K_p^{\mathcal{C}}$ \\
\midrule
$Q_{p+1}^{\mathcal{A}}$ & $-0.73$ & $+14.34$ \\
$Q_{p+1}^{\mathcal{B}}$ & $+15.41$ & $+9.72$ \\
$Q_{p+1}^{\mathcal{C}}$ & $-0.52$ & $+14.49$ \\
\bottomrule
\end{tabular}
\label{tab:compatibility_qk}
\vspace{-2.5em}
\end{wraptable}

The resulting pattern is strongly context dependent (Table~\ref{tab:compatibility_qk}). Under the original-context key $K_p^{\mathcal{A}/\mathcal{B}}$, only $Q_{p+1}^{\mathcal{B}}$ produces a large positive margin, while $Q_{p+1}^{\mathcal{A}}$ and $Q_{p+1}^{\mathcal{C}}$ remain near the incompatible baseline. Under the carry-flipped key $K_p^{\mathcal{C}}$, the pattern reverses: the two $d_p^W$-conditioned queries $Q_{p+1}^{\mathcal{A}}$ and $Q_{p+1}^{\mathcal{C}}$ produce the strongest margins. The remaining pairing, $Q_{p+1}^{\mathcal{B}}K_p^{\mathcal{C}}$, is weaker but need not become erroneous because $d_p^{\mathrm{GT}}$ is not guaranteed to belong to either carry route under the counterfactual context. When it is off-route, the behavior is consistent with the off-route control in Table~\ref{tab:readback_behavior}.

Thus, the compatibility effect is relational rather than attached to a fixed query or key.
The cached $K_p$ provides the arithmetic-context-conditioned side of the local carry alternatives, while $Q_{p+1}$ acts as a probe conditioned on the digit just read back. Their $Q_{p+1}\!\cdot\!K_p$ interaction determines how strongly that digit engages the locally available carry routes. 
When the selected route is incompatible with the context, the resulting branch remains distinguishable downstream in $\mathrm{Margin}_{p+1}$, predictive entropy, and representation geometry (Figure~\ref{fig:endpoints}).

As this signal emerges only after a candidate digit has been read back, standard autoregressive decoding cannot use it to revise the already emitted digit. It can, however, provide good guidance for comparison among tentative candidates, motivating our correction method in Section~\ref{sec:correction}.

\section{Mechanism-Guided Inference-Time Correction}
\label{sec:correction}

The preceding analysis provides two complementary signals for correction. H24/H27 identify the locally relevant carry alternative, while entropy across L34--L36 strongly separates compatible from incompatible read-back states (Figure~\ref{fig:endpoints}). We combine them into a training-free inference-time rule requiring neither labeled correction data nor a learned verifier.

\paragraph{Route-guided entropy correction.}
Let $d_p$ be the model's greedy proposal. We compare its H24/H27 target-edge preferences to determine whether $d_p$ can be uniquely assigned to the lower- or higher-carry route. When such an assignment is available, it identifies a single adjacent alternative. Otherwise, we fall back to the full three-candidate neighborhood:
\begin{equation}
\mathcal{C}_p(d_p)=
\begin{cases}
\{d_p,d_p+1\},
& d_p=d_{\mathrm{H24}}^\star \neq d_{\mathrm{H27}}^\star,\\[2pt]
\{d_p,d_p-1\},
& d_p=d_{\mathrm{H27}}^\star \neq d_{\mathrm{H24}}^\star,\\[2pt]
\{d_p-1,d_p,d_p+1\},
& \text{otherwise}.
\end{cases}
\label{eq:route_candidates}
\end{equation}
For each $d\in\mathcal{C}_p(d_p)$, we tentatively read it back and compute the next-position full-vocabulary entropy $H^{(L)}_{p+1}(d)$ at $L\in\mathcal L=\{\mathrm{L34},\mathrm{L35},\mathrm{L36}\}$. We then commit a replacement only when all three layers select the same minimum-entropy candidate\footnote{Although L34 alone is highly discriminative, single-layer entropy selection has relatively lower false-positive preservation. Detailed ablations appear in Appendix~\ref{app:correction_ablations}.}:
\begin{equation}
\widehat d^{(L)}
=
\arg\min_{d\in\mathcal{C}_p(d_p)} H^{(L)}_{p+1}(d),
\qquad
\widetilde d_p=
\begin{cases}
\widehat d^{(L34)},
& \widehat d^{(L34)}=\widehat d^{(L35)}=\widehat d^{(L36)},\\
d_p,
& \text{otherwise}.
\end{cases}
\label{eq:correction}
\end{equation}
Thus, routing proposes the competing carry hypothesis and downstream uncertainty decides whether to accept it. We retain $d_p$ when the layers disagree.

\paragraph{Baselines and results.}
We evaluate this method against several training-required correction baselines, including re-prompting~\citep{sun2025probing}, linear steering~\citep{bhalla2024towards}, hard replacement with a Target-state probe, and the Dual-stream probe of~\citet{wen2026shape}. We also introduce another training-required Next-state probe that predicts the target digit after read-back, exploiting the stronger separability available at $p+1$.

\begin{wraptable}{r}{0.45\linewidth}
\vspace{-2.2em}
\centering
\small
\setlength{\tabcolsep}{3pt}
\caption{\textbf{Inference-time correction.} Test on 1,000 held-out questions.}
\vspace{0.5em}
\begin{tabular}{lcc}
\toprule
Method & Token Acc. & Ques Acc. \\
\midrule
\textbf{Original} & 92.07\% & 60.9\% \\
\midrule
\multicolumn{3}{@{}l}{\textbf{Training-required}} \\
Re-prompting & 92.17\% & 61.4\% \\
Steering & 95.50\% & 63.5\% \\
Dual-stream probe & 93.71\% & 59.3\% \\
Target-state probe & 96.09\% & 66.4\% \\
Next-state probe (ours) & \textbf{97.96\%} & \textbf{84.4\%} \\
\midrule
\multicolumn{3}{@{}l}{\textbf{Training-free (ours)}} \\
Entropy & 95.82\% & 77.9\% \\
Route+Entropy & \textbf{96.57\%} & \textbf{81.7\%} \\
\bottomrule
\end{tabular}
\label{tab:inference_time_correction}
\vspace{-1.5em}
\end{wraptable}

Route+Entropy reaches 96.57\% token accuracy and 81.7\% question (whole answer) accuracy, outperforming most training-required baselines and approaching the Next-state probe at 84.4\%. The latter benefits from labeled supervision, whereas Route+Entropy uses only routing and uncertainty signals already present in the model.

Entropy is a second training-free variant that applies the same L34--L36 consensus to all three local candidates $\{d_p-1,d_p,d_p+1\}$. Its lower question accuracy of 77.9\% shows that retaining the off-route alternative degrades correction. This provides a validation of the routing mechanism beyond its causal characterization above. Additional analyses and results for other models appear in Appendix~\ref{app:correction}.

\section{Related Work}
\paragraph{Arithmetic mechanisms and errors.}
Mechanistic studies have recovered digit-wise addition algorithms in task-trained Transformers~\citep{quirke2024addition,quirke2025addsub}, while analyses of pretrained LLMs identify arithmetic computation through heuristic circuits and structured numerical representations~\citep{nikankin2025arithmetic,zhou2024pre}.
 {
\citet{stolfo2023mechanistic} identify attention-mediated arithmetic information transfer and subsequent MLP computation, while \citet{mamidanna2025all} show that mental arithmetic concentrates at the final token.
\citet{ameisen2025circuit} trace arithmetic circuits with fixed attention patterns, whereas we examine how QK interactions route naturally occurring errors after read-back.
}
For multi-operand addition, carry handling is a central failure mode: limited lookahead can break under cascading carries~\citep{baeumel2025lookahead}, while \citet{wen2026shape} relate off-by-one digit errors to the geometry and quantization of carry representations.
We build on this work by following a natural first error across time, from the carry-sensitive computation that produces it to the routing induced after read-back.

\paragraph{Internal error signals and correction.}
Internal states can retain information about errors even when generation is incorrect. Arithmetic probes can decode predicted and ground-truth answers and support selective correction~\citep{sun2025probing}, while mechanistic analyses of explicit validation identify attention circuits associated with arithmetic inconsistency~\citep{bertolazzi2025validation}. 
More broadly, post-answer representations can support error detection and correction~\citep{kumaran2026errors}, and uncertainty has been used to guide test-time intervention~\citep{wang2022self}. 
Our setting instead traces natural digit errors as they are read back: matched digit/context counterfactuals localize compatibility-sensitive computation to carry routing, whose proposals combine with late-layer uncertainty to provide a training-free correction signal.

\section{Conclusion and Discussion}
\label{sec:discussion}
This paper links the generation and propagation of local arithmetic errors. Weak carry-sensitive influence can produce an off-by-one digit, whose read-back then redirects the next computation through localized lower-/higher-carry routing. Yet committing to the wrong route does not erase arithmetic structure: downstream states still distinguish incompatible from compatible continuations after the erroneous digit has been emitted. Our correction method exploits this one-token-late signal by evaluating candidate branches before commitment.

Our analysis benefits from single-digit tokenization, which provides a direct alignment between generated digits and internal arithmetic states. Multi-digit tokenization may entangle several decimal positions and complicate this correspondence. 
Moreover, although the broader generation--routing--compatibility pattern recurs across model families, architectures, and addition difficulties (see Appendices~\ref{app:other_models} and~\ref{app:correction}), our empirical focus remains addition.
Whether analogous generation--routing--compatibility dynamics govern errors in more general reasoning tasks remains an open question.

\subsection*{AI use statement}
Generative AI tools were used to assist with manuscript organization, language revision, LaTeX preparation, literature search, and code-related development. They were also used to discuss and refine the presentation and interpretation of experimental analyses. All experimental results, methodological decisions, citations, and scientific claims were reviewed and verified by the authors. The authors take full responsibility for the final content of the paper.

\subsection*{Ethics statement}
This study uses synthetic arithmetic tasks and does not involve human participants or personal data. Its conclusions concern controlled arithmetic behavior and should not be interpreted as evidence of general-purpose error awareness.

\subsection*{Reproducibility statement}
We provide detailed model configurations, prompting and dataset
construction procedures, counterfactual construction, intervention
protocols, evaluation metrics, and cross-model analyses in the
appendices. All reported experiments use publicly available model
checkpoints with specified revisions and deterministic decoding
where applicable. Our code and arithmetic question pool are
publicly available at
\url{https://github.com/RL-MIND/Wrong-Turn-in-Addition}.

\bibliography{references}

@inproceedings{wen2026shape,
  title = {The Shape of Addition: Geometric Structures of Arithmetic in Large Language Models},
  author = {Wen, Liuyuan and Zhu, Xun and Huang, Lihao and Li, Wenbin and Gao, Yang},
  booktitle = {Proceedings of the 43rd International Conference on Machine Learning},
  year = {2026},
  url = {https://arxiv.org/abs/2606.03645}
}

@article{yang2025qwen3,
  title = {{Qwen3} Technical Report},
  author = {Yang, An and Li, Anfeng and Yang, Baosong and Zhang, Beichen and Hui, Binyuan and Zheng, Bo and Yu, Bowen and Gao, Chang and Huang, Chengen and Lv, Chen and others},
  journal = {arXiv preprint arXiv:2505.09388},
  year = {2025},
  url = {https://arxiv.org/abs/2505.09388}
}

@inproceedings{quirke2024addition,
  title = {Understanding Addition in Transformers},
  author = {Quirke, Philip and Barez, Fazl},
  booktitle = {The Twelfth International Conference on Learning Representations},
  year = {2024},
  url = {https://openreview.net/forum?id=rIx1YXVWZb}
}

@article{quirke2025addsub,
  title = {Understanding Addition and Subtraction in Transformers},
  author = {Quirke, Philip and Neo, Clement and Barez, Fazl},
  journal = {arXiv preprint arXiv:2402.02619v9},
  year = {2025},
  note = {Version 9, revised February 2025},
  url = {https://arxiv.org/abs/2402.02619v9}
}

@inproceedings{baeumel2025lookahead,
  title={The lookahead limitation: Why multi-operand addition is hard for llms},
  author={Baeumel, Tanja and Van Genabith, Josef and Ostermann, Simon},
  booktitle={Proceedings of the 8th BlackboxNLP Workshop: Analyzing and Interpreting Neural Networks for NLP},
  pages={250--262},
  year={2025}
}

@inproceedings{sun2025probing,
  title = {Probing for Arithmetic Errors in Language Models},
  author = {Sun, Yucheng and Stolfo, Alessandro and Sachan, Mrinmaya},
  booktitle = {Proceedings of the 2025 Conference on Empirical Methods in Natural Language Processing},
  year = {2025},
  pages = {8111--8128},
  publisher = {Association for Computational Linguistics},
  doi = {10.18653/v1/2025.emnlp-main.411},
  url = {https://aclanthology.org/2025.emnlp-main.411/}
}

@inproceedings{nanda2023grokking,
  title = {Progress Measures for Grokking via Mechanistic Interpretability},
  author = {Nanda, Neel and Chan, Lawrence and Lieberum, Tom and Smith, Jess and Steinhardt, Jacob},
  booktitle = {The Eleventh International Conference on Learning Representations},
  year = {2023},
  url = {https://openreview.net/forum?id=9XFSbDPmdW}
}

@article{mcinnes2018umap,
  title = {{UMAP}: Uniform Manifold Approximation and Projection for Dimension Reduction},
  author = {McInnes, Leland and Healy, John and Melville, James},
  journal = {arXiv preprint arXiv:1802.03426},
  year = {2018},
  url = {https://arxiv.org/abs/1802.03426}
}

@misc{nostalgebraist2020logitlens,
  title = {Interpreting {GPT}: The Logit Lens},
  author = {{nostalgebraist}},
  year = {2020},
  howpublished = {LessWrong},
  url = {https://www.lesswrong.com/posts/AcKRB8wDpdaN6v6ru/interpreting-gpt-the-logit-lens}
}

@article{belrose2023tuned,
  title = {Eliciting Latent Predictions from Transformers with the Tuned Lens},
  author = {Belrose, Nora and Ostrovsky, Igor and McKinney, Lev and Furman, Zach and Smith, Logan and Halawi, Danny and Biderman, Stella and Steinhardt, Jacob},
  journal = {arXiv preprint arXiv:2303.08112},
  year = {2023},
  url = {https://arxiv.org/abs/2303.08112}
}

@inproceedings{nikankin2025arithmetic,
  title={Arithmetic without algorithms: Language models solve math with a bag of heuristics},
  author={Nikankin, Yaniv and Reusch, Anja and Mueller, Aaron and Belinkov, Yonatan},
  booktitle={International Conference on Learning Representations},
  volume={2025},
  pages={55939--55965},
  year={2025}
}

@article{zhou2024pre,
  title={Pre-trained large language models use fourier features to compute addition},
  author={Zhou, Tianyi and Fu, Deqing and Sharan, Vatsal and Jia, Robin},
  journal={Advances in Neural Information Processing Systems},
  volume={37},
  pages={25120--25151},
  year={2024}
}

@inproceedings{bertolazzi2025validation,
  title={The validation gap: A mechanistic analysis of how language models compute arithmetic but fail to validate it},
  author={Bertolazzi, Leonardo and Mondorf, Philipp and Plank, Barbara and Bernardi, Raffaella},
  booktitle={Proceedings of the 2025 Conference on Empirical Methods in Natural Language Processing},
  pages={29375--29412},
  year={2025}
}

@article{kumaran2026errors,
  title={How llms detect and correct their own errors: The role of internal confidence signals},
  author={Kumaran, Dharshan and Patraucean, Viorica and Osindero, Simon and Veli{\v{c}}kovi{\'c}, Petar and Daw, Nathaniel},
  journal={arXiv preprint arXiv:2604.22271},
  year={2026}
}

@article{wang2022self,
  title={Self-consistency improves chain of thought reasoning in language models},
  author={Wang, Xuezhi and Wei, Jason and Schuurmans, Dale and Le, Quoc and Chi, Ed and Narang, Sharan and Chowdhery, Aakanksha and Zhou, Denny},
  journal={arXiv preprint arXiv:2203.11171},
  year={2022}
}

@article{bhalla2024towards,
  title={Towards unifying interpretability and control: Evaluation via intervention},
  author={Bhalla, Usha and Srinivas, Suraj and Ghandeharioun, Asma and Lakkaraju, Himabindu},
  journal={arXiv preprint arXiv:2411.04430},
  year={2024}
}

@inproceedings{cho2025arithmetic,
  title={Arithmetic Transformers Can Length-Generalize in Both Operand Length and Count},
  author={Cho, Hanseul and Cha, Jaeyoung and Bhojanapalli, Srinadh and Yun, Chulhee},
  booktitle={International Conference on Learning Representations},
  volume={2025},
  pages={79987--80029},
  year={2025}
}

@article{bie2026ai,
  title={AI-rithmetic},
  author={Bie, Alex and Dick, Travis and Kulesza, Alex and Raghavan, Prabhakar and Raman, Vinod and Vassilvitskii, Sergei},
  journal={arXiv preprint arXiv:2602.10416},
  year={2026}
}

@inproceedings{yan2025large,
  title={Do large language models truly grasp addition? A rule-focused diagnostic using two-integer arithmetic},
  author={Yan, Yang and Lu, Yu and Xu, Renjun and Lan, Zhenzhong},
  booktitle={Proceedings of the 2025 Conference on Empirical Methods in Natural Language Processing},
  pages={13478--13494},
  year={2025}
}

@inproceedings{luong2025towards,
  title={Towards robust mathematical reasoning},
  author={Luong, Minh-Thang and Hwang, Dawsen and Nguyen, Hoang H and Ghiasi, Golnaz and Chervonyi, Yuri and Seo, Insuk and Kim, Junsu and Bingham, Garrett and Lee, Jonathan and Mishra, Swaroop and others},
  booktitle={Proceedings of the 2025 Conference on Empirical Methods in Natural Language Processing},
  pages={35406--35430},
  year={2025}
}

@article{feng2026towards,
  title={Towards autonomous mathematics research},
  author={Feng, Tony and Trinh, Trieu H and Bingham, Garrett and Hwang, Dawsen and Chervonyi, Yuri and Jung, Junehyuk and Lee, Joonkyung and Pagano, Carlo and Kim, Sang-hyun and Pasqualotto, Federico and others},
  journal={arXiv preprint arXiv:2602.10177},
  year={2026}
}

@misc{qwen2026qwen35,
  title  = {{Qwen3.5}: Towards Native Multimodal Agents},
  author = {{Qwen Team}},
  month  = {February},
  year   = {2026},
  url    = {https://qwen.ai/blog?id=qwen3.5}
}

@misc{qwen2026qwen38,
  title  = {{Qwen3.8}: Model Family},
  author = {{Qwen Team}},
  year   = {2026},
  howpublished = {Hugging Face model card},
  url    = {https://huggingface.co/Qwen/Qwen3.8-27B}
}

@article{gemma2025gemma3,
  title   = {{Gemma 3} Technical Report},
  author  = {{Gemma Team}},
  journal = {arXiv preprint arXiv:2503.19786},
  year    = {2025},
  url     = {https://arxiv.org/abs/2503.19786}
}

@article{yang2024gated,
  title   = {Gated Delta Networks: Improving {Mamba2} with Delta Rule},
  author  = {Yang, Songlin and Kautz, Jan and Hatamizadeh, Ali},
  journal = {arXiv preprint arXiv:2412.06464},
  year    = {2024},
  url     = {https://arxiv.org/abs/2412.06464}
}

@inproceedings{stolfo2023mechanistic,
  title = {A Mechanistic Interpretation of Arithmetic Reasoning in Language Models using Causal Mediation Analysis},
  author = {Stolfo, Alessandro and Belinkov, Yonatan and Sachan, Mrinmaya},
  booktitle = {Proceedings of EMNLP},
  pages = {7035--7052},
  year = {2023},
  doi = {10.18653/v1/2023.emnlp-main.435}
}

@inproceedings{mamidanna2025all,
  title = {All for One: {LLM}s Solve Mental Math at the Last Token With Information Transferred From Other Tokens},
  author = {Mamidanna, Siddarth and Rai, Daking and Yao, Ziyu and Zhou, Yilun},
  booktitle = {Proceedings of EMNLP},
  pages = {30747--30760},
  year = {2025},
  doi = {10.18653/v1/2025.emnlp-main.1565}
}

@misc{ameisen2025circuit,
  title = {Circuit Tracing: Revealing Computational Graphs in Language Models},
  author = {Ameisen, Emmanuel and Lindsey, Jack and Pearce, Adam and Gurnee, Wes and Turner, Nicholas L. and others},
  year = {2025},
  url = {https://transformer-circuits.pub/2025/attribution-graphs/methods.html}
}
\bibliographystyle{iclr2027_conference}


\clearpage
\appendix
\startcontents[appendix]

\begingroup
\hypersetup{hidelinks}
\section*{Appendix Contents}
\printcontents[appendix]{}{1}{\setcounter{tocdepth}{2}}
\endgroup

\clearpage
\section{Prompting and Dataset Construction}
\label{app:data_construction}

\subsection{Main-Model Setup and Prompting}
Unless otherwise stated, the main-text experiments use Qwen3-4B-Instruct-2507~\citep{yang2025qwen3}. We study addition of three 10-digit integers and use greedy decoding throughout. Answer positions are indexed from left to right, with $p=0$ denoting the most significant generated digit. 

Since the sum of three 10-digit integers can contain either 10 or 11 digits, the same $p$ would otherwise correspond to different decimal significances across examples. We therefore retain only problems whose exact answer has 11 digits, which form the larger subset in our generated pool. Under this restriction, position $p$ always corresponds to decimal significance $k=10-p$. 

Following~\citet{wen2026shape}, we use the model's standard chat template with an explicit assistant-side arithmetic prefix. The user is instructed to return only the numerical answer, after which the expression, an equals sign, and a space are appended to the assistant prefix before decoding. Thus, the model begins generation directly at the first answer digit. An illustrative example is

\begin{tcolorbox}[
    colback=gray!10,
    colframe=gray!50,
    title=Illustrative Prompt and First-Error Generation
]
\small
\texttt{[User Control Tokens]}\\
\texttt{Calculate 4837261054 + 6719053288 + 2543187691.}\\
\texttt{Only output a number. Don't output commas.}\\[2mm]
\texttt{[Assistant Control Tokens]}\\
\texttt{4837261054 + 6719053288 + 2543187691 = }\textbf{\texttt{1\textit{3}999502033}}
\end{tcolorbox}

In this example, the model outputs \textbf{\texttt{1\textit{3}999502033}} while the exact sum is \texttt{14099502033}. Thus, the model first deviates at $p=1$, producing \texttt{3} instead of the ground-truth digit \texttt{4} after correctly generating $d_0=1$. We verify that, under this prompt, each digit is represented by a single token, giving a one-to-one correspondence between answer positions and read-back digit tokens.

\subsection{Natural First-Error Screening}
\label{app:error_screening}

We first use a separate screening cohort of 10,000 three-operand addition problems to characterize naturally occurring errors (Table~\ref{tab:app_error_frequency}). Generation is inspected from left to right, and the first position at which the generated digit differs from the exact answer is recorded. Thus, every first-error source has a correct generated prefix: $d_{<p}=d_{<p}^{\mathrm{GT}},
d_p^W\neq d_p^{\mathrm{GT}}$.
We call a first error \emph{off-by-one} when $(d_p^W-d_p^{\mathrm{GT}})\bmod 10\in\{1,9\}$.

\begin{table}[h]
\centering
\small
\vspace{-2em}
\caption{\textbf{Natural first-error screening by answer position.}}
\vspace{0.5em}
\label{tab:app_error_frequency}
\begin{tabular}{cccc}
\toprule
$p$ & Off-by-one & All first errors & Off-by-one (\%)\\
\midrule
0 & 226 & 235 & 96.17\\
1 & 254 & 278 & 91.37\\
2 & 189 & 191 & 98.95\\
3 & 328 & 330 & 99.39\\
4 & 547 & 599 & 91.32\\
5 & 504 & 685 & 73.58\\
6 & 405 & 447 & 90.60\\
7 & 327 & 345 & 94.78\\
8 & 209 & 221 & 94.57\\
9 & 190 & 214 & 88.79\\
10 & 0 & 1 & 0.00\\
all & 3179 & 3546 & 89.65 \\
\bottomrule
\end{tabular}
\end{table}

This screening population is used only to estimate the prevalence and position distribution of natural errors; it is distinct from the balanced datasets used for mechanistic interventions. For example, at the main position $p=1$, 254 of 278 natural first errors are off-by-one.

\subsection{Balanced Carry-Transition Cohorts}

The mechanistic datasets are stratified by the incoming carry at the target position. We consider the four admissible one-step transitions
\[
\mathcal T
=
\{
0\!\rightarrow\!1,\,
1\!\rightarrow\!0,\,
1\!\rightarrow\!2,\,
2\!\rightarrow\!1
\},
\]
where $a\!\rightarrow\!b$ means that the ground-truth incoming carry is $c_p=a$ and the off-by-one alternative digit corresponds to the carry hypothesis $b$.
At the boundary position $p=0$, answer-length constraints make only a subset of these transitions arithmetically feasible; we therefore use only the feasible transition strata there, rather than enforcing the four-way balance below.

For every interior analyzed position $p>0$, the first-error dataset contains 200 eligible natural first-error sources for each transition:
\begin{equation}
\mathcal D_p^{\mathrm{FE}}
=
\bigcup_{(a\rightarrow b)\in\mathcal T}
\mathcal D_{p,a\rightarrow b}^{\mathrm{FE}},
\qquad
\left|
\mathcal D_{p,a\rightarrow b}^{\mathrm{FE}}
\right|=200.
\label{eq:app_fe_dataset}
\end{equation}
Each retained source satisfies $c_p=a$ and $c_p^W=b$, where $c_p^W$ is the carry hypothesis implied by the naturally generated adjacent digit $d_p^W$. Each source is subsequently expanded into the matched Cases $\mathcal A/\mathcal B/\mathcal C$ described below.

We construct a separate correct-control dataset with the same transition balance:
\begin{equation}
\mathcal D_p^{\mathrm{CC}}
=
\bigcup_{(a\rightarrow b)\in\mathcal T}
\mathcal D_{p,a\rightarrow b}^{\mathrm{CC}},
\qquad
\left|
\mathcal D_{p,a\rightarrow b}^{\mathrm{CC}}
\right|=200.
\label{eq:app_cc_dataset}
\end{equation}
Each element is a matched pair $(X^{\mathrm{CC}},X^{\prime\mathrm{CC}})$ for which both problems are naturally correct through position $p$, while the incoming carry changes from $a$ to $b$. The two directions originating from $c_p=1$ are treated as separate strata, with 200 pairs for $1\!\rightarrow\!0$ and 200 for $1\!\rightarrow\!2$.

\begin{table}[h]
\centering
\small
\vspace{-1.5em}
\caption{\textbf{Balanced datasets at each interior analyzed position.}
An FE source yields one matched $\mathcal A/\mathcal B/\mathcal C$ triplet, whereas a CC source yields one original/carry-flipped pair.}
\vspace{0.5em}
\label{tab:app_cohorts}
\begin{tabular}{ccc}
\toprule
Carry transition & FE sources & CC pairs\\
\midrule
$0\!\rightarrow\!1$ & 200 & 200\\
$1\!\rightarrow\!0$ & 200 & 200\\
$1\!\rightarrow\!2$ & 200 & 200\\
$2\!\rightarrow\!1$ & 200 & 200\\
\midrule
Total & 800 & 800\\
\bottomrule
\end{tabular}
\end{table}

The balanced cohorts are therefore intervention datasets rather than estimates of the natural carry distribution. In particular, they should not be conflated with the screening frequencies in Table~\ref{tab:app_error_frequency}.

\subsection{Digit-Preserved Carry-Flip Construction}

For each first-error source $X^{\mathrm{FE}}$, Case $\mathcal A$ is the original natural trajectory, in which the model generates $d_p^W$ after a correct prefix. Case $\mathcal B$ keeps the same arithmetic problem and preceding prefix but reads back $d_p^{\mathrm{GT}}$ at the target position.

Case $\mathcal C$ is obtained from a new arithmetic problem $X^{\prime\mathrm{FE}}$. We modify only lower-significance operand digits that determine the incoming carry to the target column, while leaving the target raw sum unchanged. A proposed carry flip is retained only if
\begin{equation}
r_p'=r_p,
\qquad
c_p'=c_p^W,
\qquad
d_p^{\prime\mathrm{GT}}=d_p^W,
\qquad
d_j^{\prime\mathrm{GT}}=d_j^{\mathrm{GT}}
\quad (j\neq p),
\label{eq:app_carry_flip}
\end{equation}
and the model naturally generates $X^{\prime\mathrm{FE}}$ correctly through position $p$. The construction therefore changes the objective carry context of the target digit while preserving the answer length, the answer prefix preceding $p$, and every ground-truth answer digit other than $d_p$.

The resulting triplet has the form
\[
\mathcal A=(X^{\mathrm{FE}},d_p^W),
\qquad
\mathcal B=(X^{\mathrm{FE}},d_p^{\mathrm{GT}}),
\qquad
\mathcal C=(X^{\prime\mathrm{FE}},d_p^W).
\]
Consequently, $\mathcal A/\mathcal B$ changes the read-back digit at fixed arithmetic context, whereas $\mathcal A/\mathcal C$ preserves the read-back digit while changing its arithmetic compatibility. By construction, all three branches share the same ground-truth continuation at $p+1$.

We also considered a fourth branch,
\[
\mathcal D=(X^{\prime\mathrm{FE}},d_p^{\mathrm{GT}}),
\]
which formally completes the crossing of the two arithmetic contexts and two read-back digits. We do not use $\mathcal D$ as a symmetric compatibility control, however, because under the carry-flipped context $d_p^{\mathrm{GT}}$ is frequently unsupported by either locally available carry route. Such cases therefore change not only arithmetic compatibility but also the routing regime, and behave as off-route interventions rather than as route-supported counterparts of Case $\mathcal C$. For this reason, the $\mathcal A/\mathcal B/\mathcal C$ construction is intended as a pair of complementary matched contrasts, not as a $2\times2$ factorial manipulation of a binary compatibility variable.

Correct-control pairs use the same carry-flip construction. Here, both $X^{\mathrm{CC}}$ and its matched carry-flipped counterpart $X^{\prime\mathrm{CC}}$ are naturally generated correctly through $p$, with $c_p=a$ and $c_p'=b$, respectively. Thus, each pair has the form
\[
(X^{\mathrm{CC}},d_p^{\mathrm{GT}}),
\qquad
(X^{\prime\mathrm{CC}},d_p^{\prime\mathrm{GT}}).
\]
These pairs provide the matched carry-sensitive direction for comparing natural first errors with successful arithmetic computation, without using a naturally erroneous recipient.

\subsection{Source-Level Bookkeeping}

All derived branches from the same source problem are treated as a single sampling unit. Whenever development and evaluation subsets are formed, an entire $\mathcal A/\mathcal B/\mathcal C$ triplet, or an entire correct-control pair, is assigned to one subset rather than split across them. Component or head selection is performed before evaluating the corresponding localized intervention.

Ground-truth digits, carries, and counterfactual validity checks are used to construct and evaluate the mechanistic datasets. They are not available to the training-free methods at inference time in Section~\ref{sec:correction}.

\clearpage
\section{Generalization across answer positions}
\label{app:position_generalization}

To test whether the routing effect is specific to the main-text position \(p=1\), we repeated the routing-address analysis at representative answer positions $p\in\{0,3,6,9\}$.
These positions span the 11-digit answer string and include both boundary cases \(p=0\) and \(p=9\). We do not analyze \(p=10\), because routing is defined through its effect on the next answer position \(p+1\), which does not exist at the final digit.

\begin{figure}[h]
    \centering
    \includegraphics[width=\linewidth]{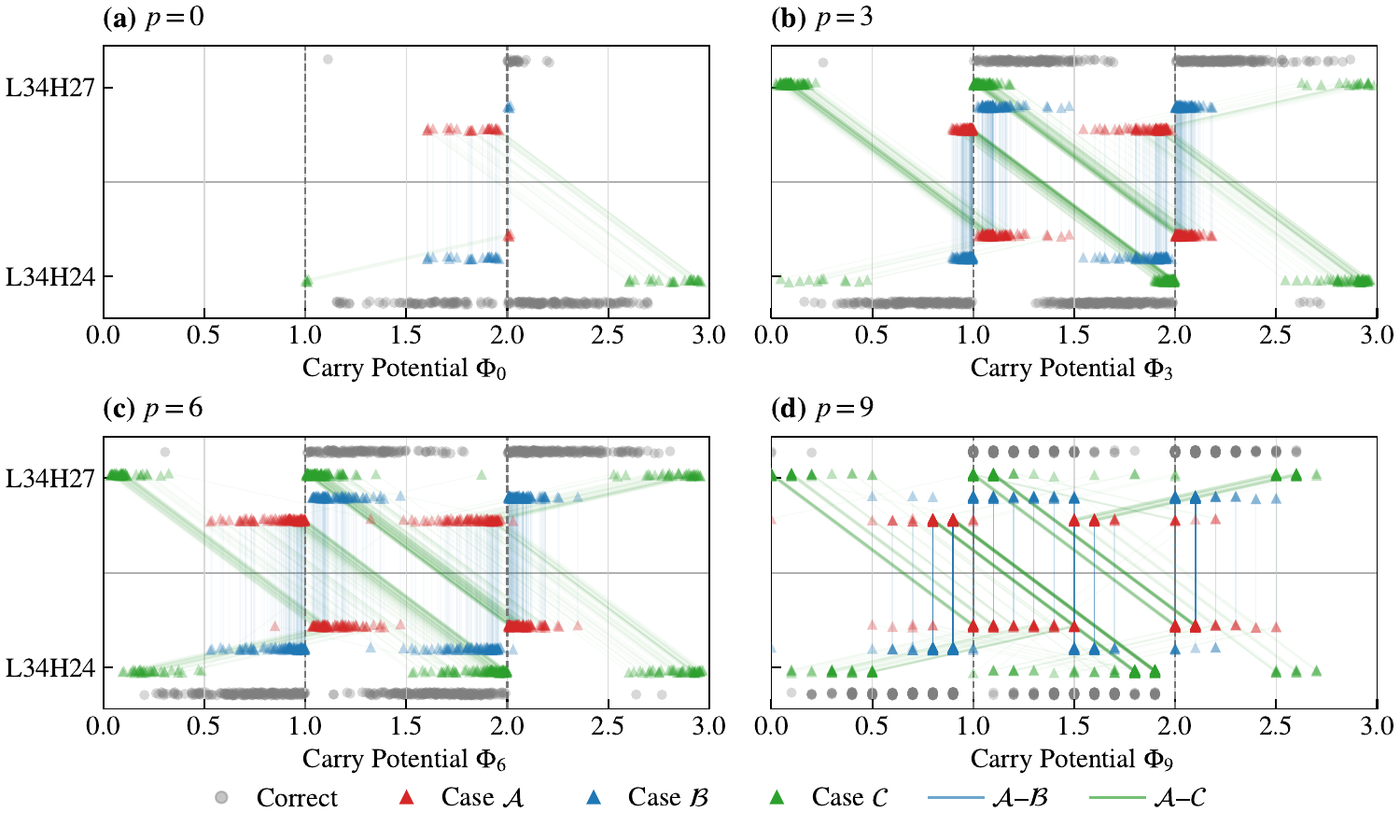}
    \vspace{-2.5em}
    \caption{\textbf{Routing-address analysis across answer positions \(p\in\{0,3,6,9\}\)}.
    Settings are similar to Figure~\ref{fig:routing_heads}.}
    \label{fig:position_generalization_routing}
\end{figure}

Figure~\ref{fig:position_generalization_routing} shows the resulting routing plots. 
Positions \(p=3,6,9\) closely match the main-text pattern. At the boundary position \(p=0\), substantially fewer triplets satisfy the strict routing-resolution criterion, but the retained triplets also show predominantly cross-head \(\mathcal A\!\to\!\mathcal B\) and \(\mathcal A\!\to\!\mathcal C\) transitions. Across these resolved cases, read-backs that change the digit (\(\mathcal A/\mathcal B\)) or change only arithmetic compatibility (\(\mathcal A/\mathcal C\)) typically switch between H24 and H27. This replicates the main conclusion that the two heads encode competing lower- and higher-carry routes, and that both digit replacement and compatibility reversal redirect the continuation through the opposite route.

The main qualification is the lower coverage at the boundary position \(p=0\). Although the resolved triplets remain qualitatively consistent with the routing pattern, many \(p=0\) triplets cannot be uniquely assigned under the strict three-candidate head criterion. One plausible source of this difference is the boundary-specific routing edge: at \(p=0\), the relevant cached key lies at the prompt boundary rather than on a preceding answer digit, so the H24/H27 addressing pattern need not behave identically to interior positions. We therefore treat \(p=0\) as supportive but less conclusive evidence.

A further boundary effect appears for the \(\mathcal C\) branches of the \(1\!\to\!0\) and \(1\!\to\!2\) transitions (refer to Figure~\ref{fig:routing_heads}). These counterfactuals lie close to the outer limits of the carry-potential range, where only one off-by-one carry direction is arithmetically feasible. We would therefore expect the lower-boundary cases to favor H24 and the upper-boundary cases to favor H27. However, many of these cases instead remain on the opposite head. We interpret this as a natural consequence of the model's continuous internal computation: the routing scores are not explicitly constrained to valid discrete carry values and can occasionally favor an out-of-range carry hypothesis beyond the feasible boundary. These cases therefore do not contradict the lower/higher carry interpretation.

Overall, these results support a position-generalized routing mechanism across representative answer positions.

\clearpage
\section{Downstream Compatibility Diagnostics}
\label{app:downstream}

This appendix expands the downstream diagnostics of Section~\ref{sec:compatibility}. We first describe the model families used in the cross-model analysis, and then examine whether the post-read-back signatures observed in the main model recur across architectures. We consider predictive entropy across layers, representation geometry, and the linear decodability of correctness before and after read-back. From now on, we include all applicable positions unless otherwise specified.

\subsection{Models and Architectural Configurations}
\label{app:downstream_models}

The main-text analysis uses Qwen3-4B-Instruct-2507. To test whether the downstream signatures depend on this particular architecture, we additionally evaluate Qwen3-30B-A3B-Instruct-2507~\citep{yang2025qwen3}, Qwen3.5-4B~\citep{qwen2026qwen35}, Qwen3.8-27B~\citep{qwen2026qwen38}, and Gemma-3-4B-IT~\citep{gemma2025gemma3}. These checkpoints span dense and mixture-of-experts Transformers, hybrid Gated DeltaNet--attention architectures~\citep{yang2024gated}, and alternating sliding/full-attention architectures. For multimodal checkpoints, our experiments use only the text backbone. Table~\ref{tab:downstream_models} summarizes the architectural features relevant to the layer-wise analyses below.

\begin{table*}[h]
\centering
\small
\setlength{\tabcolsep}{6pt}
\vspace{-1em}
\caption{\textbf{Models used for downstream diagnostic analysis.}
Q/KV counts refer to full-attention layers. Gated DeltaNet blocks in the Qwen3.5-style hybrid models use a separate recurrent head parameterization. Qwen3-4B-Instruct-2507 is the primary model used throughout the main text.}
\vspace{0.5em}
\begin{tabular}{lcccc}
\toprule
Model & Layers & Attention pattern & Full-attention layers & Q/KV heads \\
\midrule
Qwen3-4B-Instruct-2507
& 36
& Full attention
& L1--L36
& 32/8 \\

Qwen3-30B-A3B-Instruct-2507
& 48
& Full attention \& MoE
& L1--L48
& 32/4 \\

Qwen3.5-4B
& 32
& 3 Gated DeltaNet + 1 full
& L4,8,\ldots,28,32
& 16/4 \\

Qwen3.8-27B
& 64
& 3 Gated DeltaNet + 1 full
& L4,8,\ldots,60,64
& 24/4 \\

Gemma-3-4B-IT
& 34
& 5 sliding + 1 full
& L6,12,18,24,30
& 8/4 \\
\bottomrule
\end{tabular}
\label{tab:downstream_models}
\end{table*}
\subsection{Layer-Wise Predictive Entropy}
\label{app:layerwise_entropy}

We first examine when the downstream distinction between correct and erroneous continuations becomes visible in the predictive distribution. For each layer $L$, we apply a standard logit-lens projection~\citep{nostalgebraist2020logitlens,belrose2023tuned} to the state at $p+1$, after the digit $d_p$ has been read back. Specifically, we pass the intermediate state through the model's final normalization and unembedding head,
\begin{equation}
    z_{p+1}^{(L)}
    =
    W_U\,\mathrm{Norm}\!\left(h_{p+1}^{(L)}\right),
    \qquad
    \pi_{p+1}^{(L)}
    =
    \mathrm{softmax}\!\left(z_{p+1}^{(L)}\right),
\end{equation}
and compute the full-vocabulary predictive entropy
\begin{equation}
    H_{p+1}^{(L)}
    =
    -\sum_{v\in\mathcal V}
    \pi_{p+1}^{(L)}(v)
    \log \pi_{p+1}^{(L)}(v).
\end{equation}
We then compare the mean entropy of naturally correct trajectories with that of natural first errors at each layer.

\begin{figure}[h]
    \centering
    \includegraphics[width=1.0\linewidth]{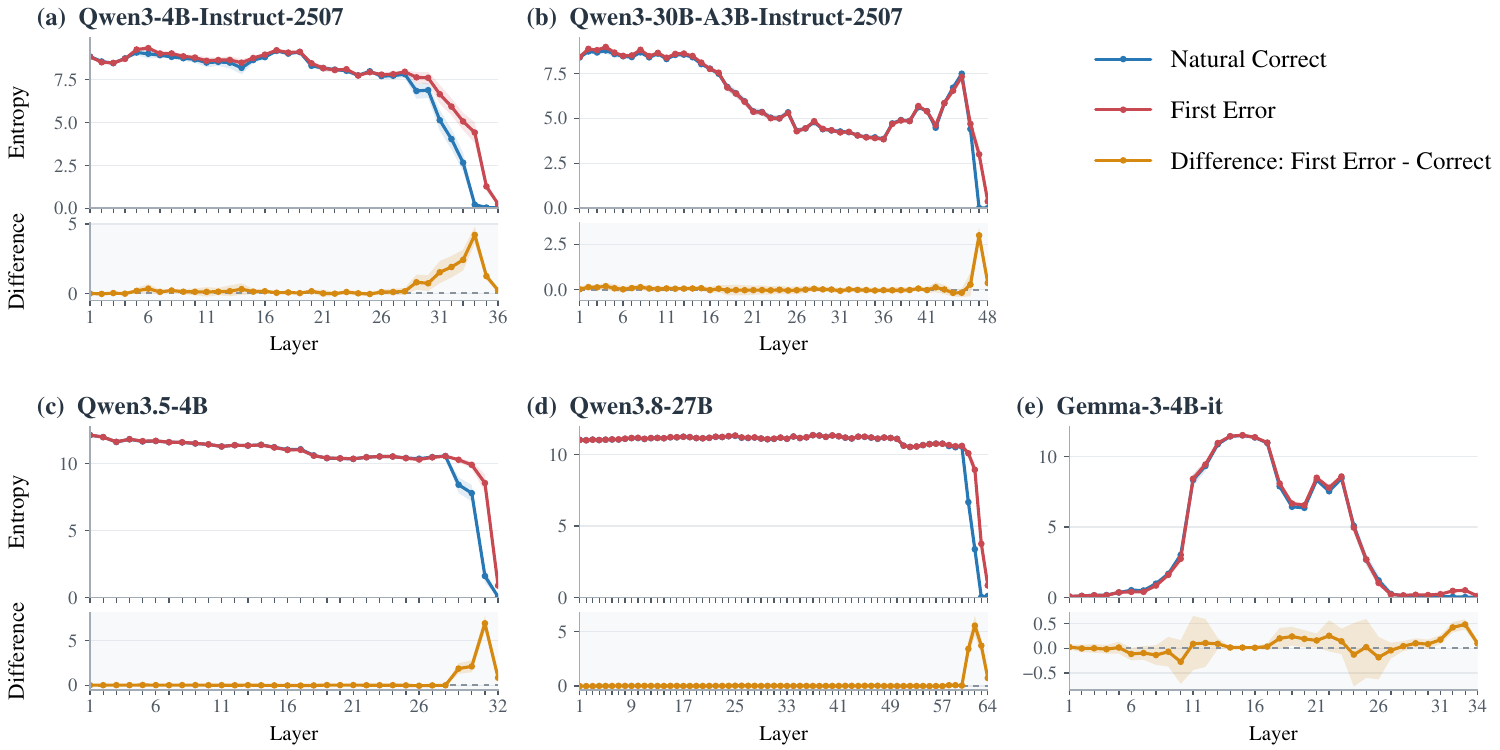}
    \caption{\textbf{Layer-wise predictive entropy after read-back across model families.}
    For each layer, we apply the model's final normalization and unembedding head to the state at $p+1$ and compute full-vocabulary entropy. Blue and red curves show naturally correct and natural first-error trajectories, respectively; the lower panels show their difference, $H_{\mathrm{FE}}-H_{\mathrm{Correct}}$. Across architectures, the strongest separation appears near the output layers.}
    \label{fig:crossmodel_entropy}
\end{figure}

Figure~\ref{fig:crossmodel_entropy} reveals a consistent late-layer separation across architectures. For most of the network, the two trajectories have highly similar entropy, indicating that the read-back error is not expressed as a uniformly elevated uncertainty signal throughout computation. The difference instead emerges sharply near the output end: first-error trajectories retain higher entropy than correct trajectories in the late layers of all five models. 
Thus, the most transferable feature is not a particular layer index, but the emergence of compatibility-sensitive uncertainty late in the computation.

\subsection{Representation Geometry after Read-Back}
\label{app:representation_geometry}

We next ask whether target-position correctness remains visible in the representation after the emitted digit has been read back. Following the visualization protocol of~\citet{wen2026shape}, we project final-layer states with UMAP~\citep{mcinnes2018umap} using cosine distance and include the output-unembedding vectors of digit tokens $0$--$9$ as semantic anchors. The key difference is temporal: rather than visualizing $h_p^{(L)}$, we visualize the next-position state $h_{p+1}^{(L)}$, while coloring each point by whether the preceding target digit $d_p$ was naturally correct or a first error.

\begin{figure}[h]
    \centering
    \includegraphics[width=0.7\linewidth]{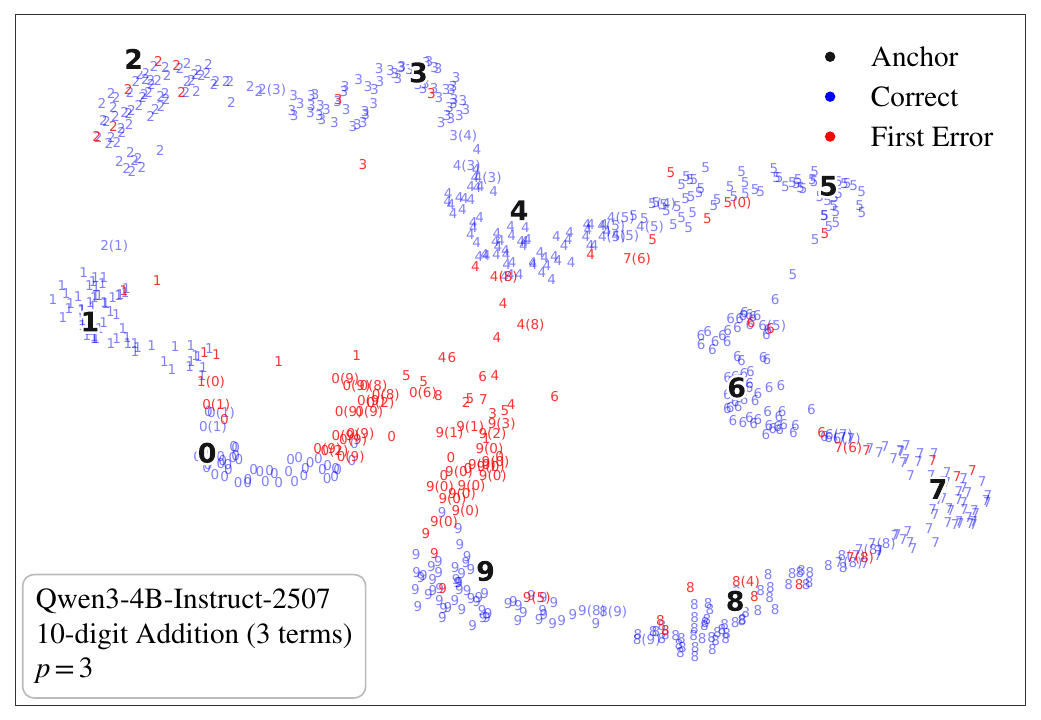}
    \caption{\textbf{Next-position representation geometry after read-back.}
    UMAP of Qwen3-4B-Instruct-2507 final-layer states $h_{p+1}^{(L)}$ at $p=3$. Black digits are the output-unembedding vectors for tokens $0$--$9$, included as semantic anchors following~\citet{wen2026shape}. Blue and red points indicate whether the preceding target digit $d_p$ was naturally correct or a first error. Each point is labeled by the digit decoded at $p+1$; when that prediction is incorrect, the ground-truth digit is shown in parentheses, e.g., $0(9)$ means $d_{p+1}^W=0$ while $d_{p+1}^{\mathrm{GT}}=9$.}
    \label{fig:nextpos_umap}
\end{figure}

Figure~\ref{fig:nextpos_umap} shows a representative example for Qwen3-4B-Instruct-2507 at $p=3$. Correct states largely follow the digit-anchored arithmetic manifold, whereas first-error states concentrate in a distinct subregion away from these basins. Thus, after $d_p$ has been read back, the geometry at $p+1$ remains strongly structured by whether the preceding digit was arithmetically compatible. Moreover, many states in this error region also produce an incorrect next digit. A prominent subset consists of $0/9$ confusions, such as $0(9)$ and $9(0)$, consistent with a carry mistake at $p$ propagating into the computation at $p+1$.

\paragraph{Quantifying manifold escape.}
To quantify the geometric deviation visible in Figure~\ref{fig:nextpos_umap}, we define a local 5-nearest-neighbor escape ratio in cosine distance. Let
\begin{equation}
\delta_{\cos}(u,v)
=
1-\frac{u^\top v}{\lVert u\rVert_2\lVert v\rVert_2},
\end{equation}
and let $\mathcal H$ denote the set of final-layer next-position states from the clean reference trajectories. For the clean reference $h_i^{\mathrm{clean}}$, define its local manifold scale as
\begin{equation}
d_{\mathrm{clean}}(i)
=
\frac{1}{5}
\sum_{j\in
\mathrm{kNN}^{\cos}_5
(h_i^{\mathrm{clean}};\,
\mathcal H\setminus h_i^{\mathrm{clean}})}
\delta_{\cos}
\!\left(
h_i^{\mathrm{clean}},
h_j^{\mathrm{clean}}
\right).
\end{equation}
For an evaluated state $h_i$, we analogously measure its distance to the clean manifold,
\begin{equation}
d_{\mathrm{to\text{-}clean}}(i)
=
\frac{1}{5}
\sum_{j\in
\mathrm{kNN}^{\cos}_5
(h_i;\,
\mathcal H\setminus h_i^{\mathrm{clean}})}
\delta_{\cos}
\!\left(
h_i,
h_j^{\mathrm{clean}}
\right),
\end{equation}
and define
\begin{equation}
R_{\mathrm{escape}}(i)
=
\frac{
d_{\mathrm{to\text{-}clean}}(i)
}{
d_{\mathrm{clean}}(i)
}.
\label{eq:escape_ratio}
\end{equation}
The paired clean reference is excluded from the neighbor search to avoid a trivial nearest-neighbor match. By construction, values near one correspond to the typical local scale of the clean manifold, whereas values above one indicate geometric escape.

\begin{figure}[h]
    \centering
    \includegraphics[width=\linewidth]{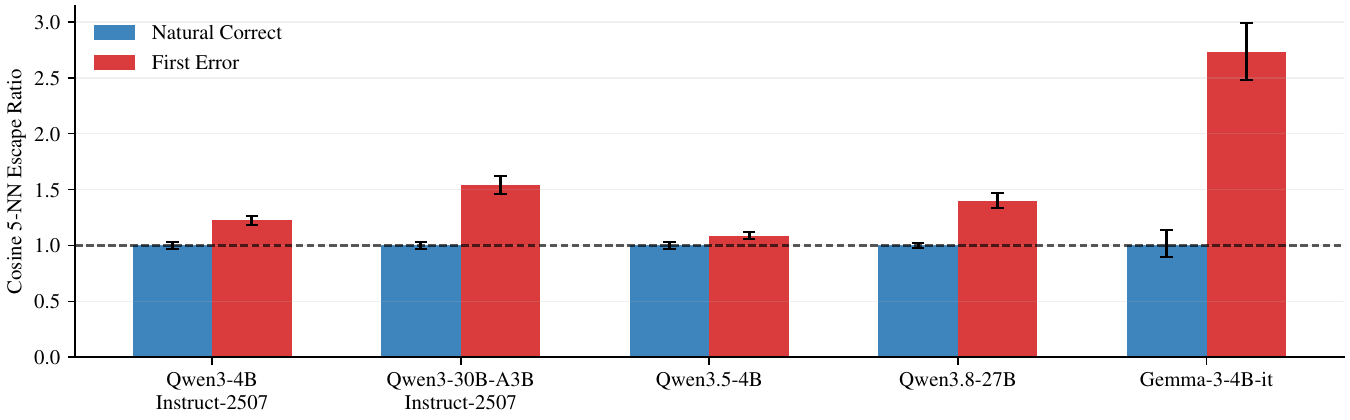}
    \caption{\textbf{Post-read-back manifold escape across models.}
    Mean cosine 5-NN escape ratio of final-layer $h_{p+1}$ states for natural-correct and first-error trajectories. The dashed line at $1$ marks the local scale of the clean representation manifold. First-error states lie farther from this manifold across all five evaluated models.}
    \label{fig:crossmodel_escape}
\end{figure}

Figure~\ref{fig:crossmodel_escape} shows the same pattern across all five evaluated models. Natural-correct states remain near the unit reference, while first-error states exhibit consistently larger escape ratios. The magnitude varies across architectures, but the direction is stable. Together with the UMAP visualization, this shows that the post-read-back representation carries a geometric signature of the preceding arithmetic error, complementing the late-layer entropy separation above.

\subsection{Correctness Becomes More Decodable after Read-Back}
\label{app:correctness_probe}

\begin{figure}[t]
    \centering
    \includegraphics[width=\linewidth]{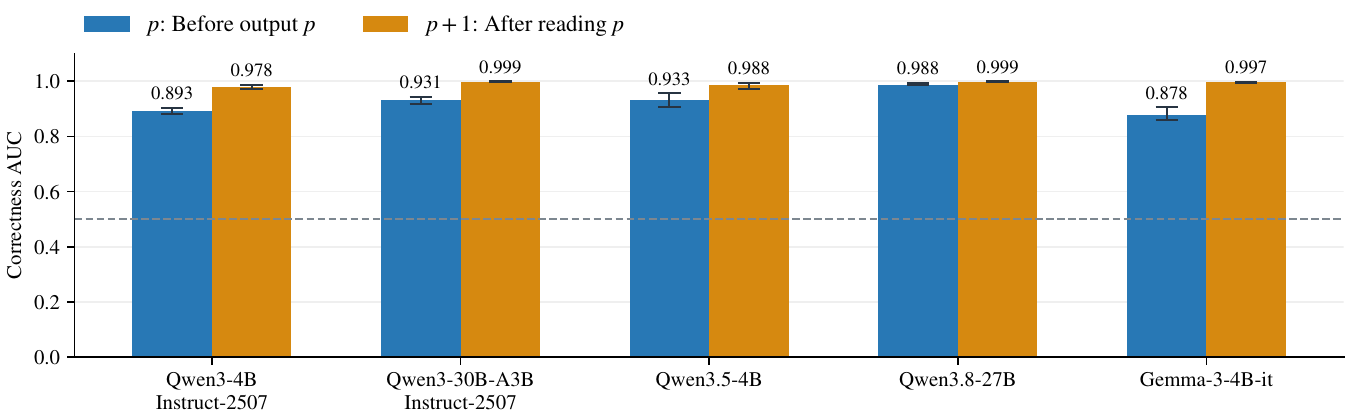}
    \caption{\textbf{Target-position correctness is more linearly separable after read-back.}
    Held-out AUROC of linear probes predicting whether $d_p$ is correct from $h_p$ before emission and from $h_{p+1}$ after $d_p$ has been read back. Correctness is already decodable at the target position, but separability increases consistently at the next position across all five models.}
    \label{fig:crossmodel_probe}
\end{figure}

Finally, we ask how explicitly target-position correctness is represented before and after the target digit is emitted. For each model, we train linear probes to predict
\[
y_p=\mathbbm{1}[d_p=d_p^{\mathrm{GT}}],
\]
using either the final-layer of target-position state $h_p^{(L)}$ or the final-layer of next-position state $h_{p+1}^{(L)}$ after $d_p$ has been read back. We report held-out AUROC in Figure~\ref{fig:crossmodel_probe}.

As expected from prior probing studies~\citep{sun2025probing,wen2026shape}, correctness is already strongly decodable from $h_p^{(L)}$. More strikingly, however, the same label becomes consistently more separable at $p+1$ across all five model families.

This temporal asymmetry is consistent with the mechanism developed in the main text. Before emission, $h_p$ contains information about the impending target decision; after read-back, the emitted digit has interacted with the cached arithmetic context and leaves a stronger downstream signature of whether that decision was compatible. 

This also helps explain why the training-required Next-state probe in Section~\ref{sec:correction} substantially outperforms the analogous Target-state probe: the post-read-back state provides a more linearly separable correctness signal for revision.

\clearpage
\section{Mechanisms in Other Models}
\label{app:other_models}

The main text establishes a lower-/higher-carry routing mechanism in Qwen3-4B-Instruct-2507. We next test how this computation is implemented in four additional models spanning different scales, architectures, and model families. We first consider Qwen3-30B-A3B-Instruct-2507 and Gemma-3-4B-IT, where the routing mechanism remains closely analogous to that of the main model. We then turn to the Qwen3.5-style Gated DeltaNet models, whose implementation differs more substantially.

\subsection{Routing Heads in Qwen3-30B and Gemma-3}
\label{app:other_transformers}

\begin{figure*}[h]
    \centering
    \includegraphics[width=\linewidth]{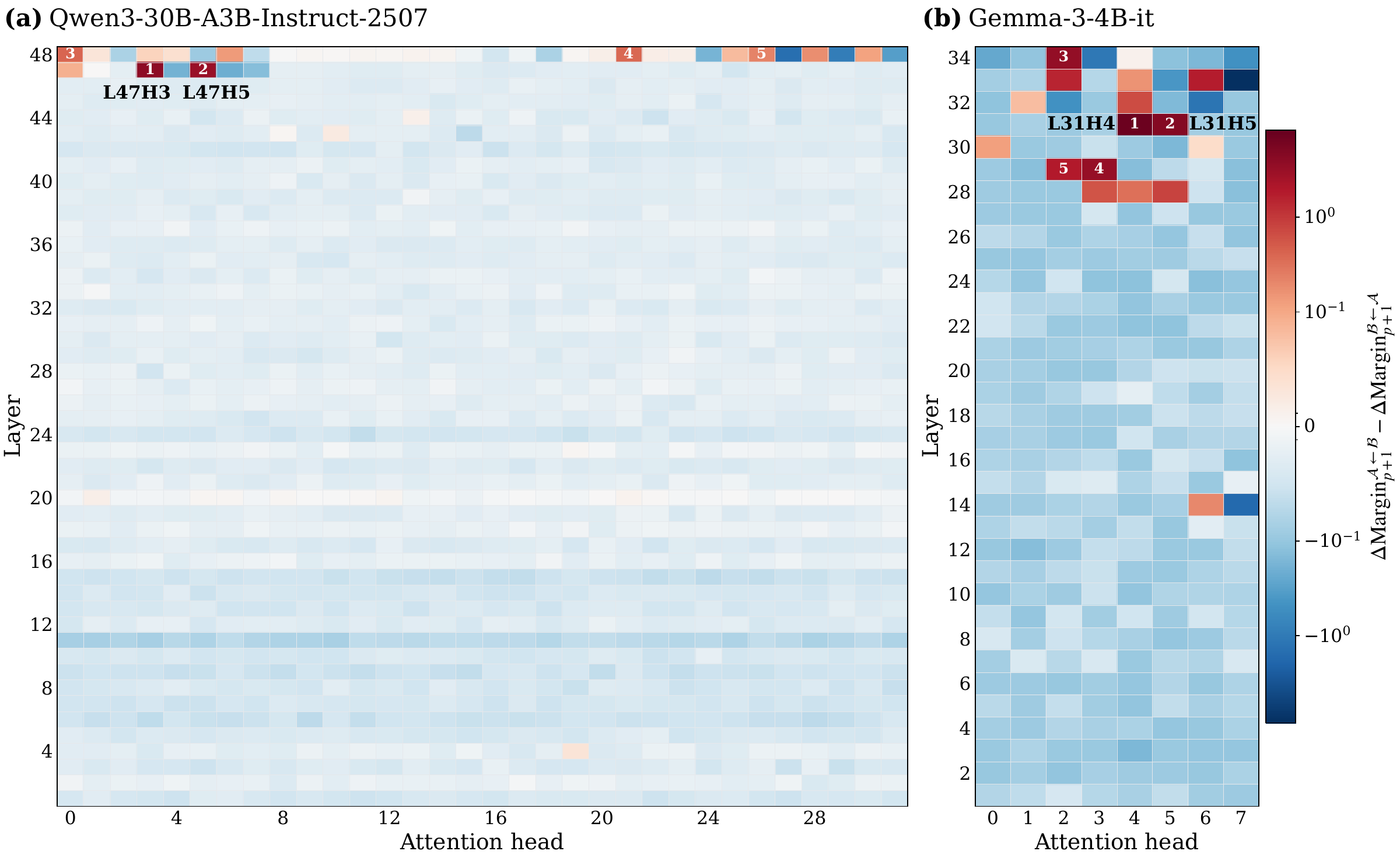}
    \caption{\textbf{Cross-model localization of carry-routing heads.}
    Bidirectional $\mathcal A/\mathcal B$ head-wise patching scores
    $\Delta\mathrm{Margin}_{p+1,h}^{\mathcal A\leftarrow\mathcal B}
    -
    \Delta\mathrm{Margin}_{p+1,h}^{\mathcal B\leftarrow\mathcal A}$
    for (\textbf{a}) Qwen3-30B-A3B-Instruct-2507 and
    (\textbf{b}) Gemma-3-4B-IT. The two highest-scoring heads are annotated in each model.}
    \label{fig:gemma_qwen30b_heatmap}
\end{figure*}

We identify routing heads using the same $\mathcal A/\mathcal B$ read-back contrast as in Section~\ref{sec:routing}. For every attention head $h$ at every layer, we perform bidirectional patching and score
\begin{equation}
\Delta\mathrm{Margin}_{p+1,h}^{\mathcal A\leftarrow\mathcal B}
-
\Delta\mathrm{Margin}_{p+1,h}^{\mathcal B\leftarrow\mathcal A}.
\label{eq:crossmodel_head_score}
\end{equation}
Large positive values identify heads whose intervention moves both branches toward the donor's continuation. Figure~\ref{fig:gemma_qwen30b_heatmap} shows the resulting scans. In Qwen3-30B-A3B-Instruct-2507, the two strongest heads are L47H3 and L47H5; in Gemma-3-4B-IT, they are L31H4 and L31H5.

We next determine the arithmetic role of each selected head. Similar to Section~\ref{sec:routing}, for every Case $\mathcal A$ example, we separately read back the three local candidates
$d\in\{d_p-1,d_p,d_p+1\}$ and select the digit maximizing that head's target-edge score. We then measure how often the naturally wrong digit is selected separately on under-carry and over-carry errors. A head that preferentially selects the wrong digit on under-carry errors corresponds to the lower-carry route, whereas the converse identifies the higher-carry route.

For Qwen3-30B-A3B-Instruct-2507, L47H3 selects the wrong digit in $100\%$ of under-carry cases and $0\%$ of over-carry cases, identifying it as the \emph{lower-carry} head. L47H5 shows the complementary preference, selecting the wrong digit in $86.67\%$ of over-carry cases but only $4\%$ of under-carry cases, and is therefore the \emph{higher-carry} head.

Gemma-3-4B-IT exhibits the same organization with reversed head identities. L31H5 selects the wrong digit in $92.95\%$ of under-carry cases and $1.11\%$ of over-carry cases, identifying the \emph{lower-carry route}. L31H4 instead selects it in $97.26\%$ of over-carry cases and $4.14\%$ of under-carry cases, identifying the \emph{higher-carry route}.

Thus, despite differences in model family and architecture, both models recover the same functional decomposition observed in Qwen3-4B: two late attention heads preferentially route the locally lower and higher carry alternatives. The layer and head identities differ, but the carry-relative roles are preserved.

\subsection{Gated DeltaNet Models}
\label{app:qwen35_deltanet}

Qwen3.5-4B and Qwen3.8-27B use Gated DeltaNet blocks, so the attention-edge mechanism identified in the Transformer models above need not transfer literally. We use Qwen3.5-4B as a representative model for fine-grained causal analysis and ask where, after read-back, the observed digit interacts with the preceding arithmetic context to affect the next prediction. We use the same Cases $\mathcal A/\mathcal B/\mathcal C$ defined in Section~\ref{sec:matched_cases}: $\mathcal A/\mathcal B$ changes the read-back digit at fixed context, whereas $\mathcal A/\mathcal C$ preserves the digit while changing its arithmetic compatibility.

In Qwen3.5-4B, each DeltaNet state head updates a \(128\times128\) recurrent matrix as
\begin{equation}
\begin{aligned}
\bar S_t &= e^{g_t} S_{t-1},\\
\delta_t &= \beta_t\!\left(v_t-\bar S_t^\top k_t\right),\\
W_t &= k_t\otimes\delta_t,\\
S_t &= \bar S_t+W_t,\\
o_t &= S_t^\top q_t/\sqrt{128}.
\end{aligned}
\label{eq:qwen35_deltanet}
\end{equation}
Here $\bar S_t$ is the decayed pre-token memory and $W_t$ is the current-token rank-1 write. For post-state interventions, we patch the recurrent state inside the DeltaNet kernel, recompute the recipient readout $S_t^\top q_t$, and continue the remaining forward pass.

\begin{figure}[h]
    \centering
    \includegraphics[width=0.8\linewidth]{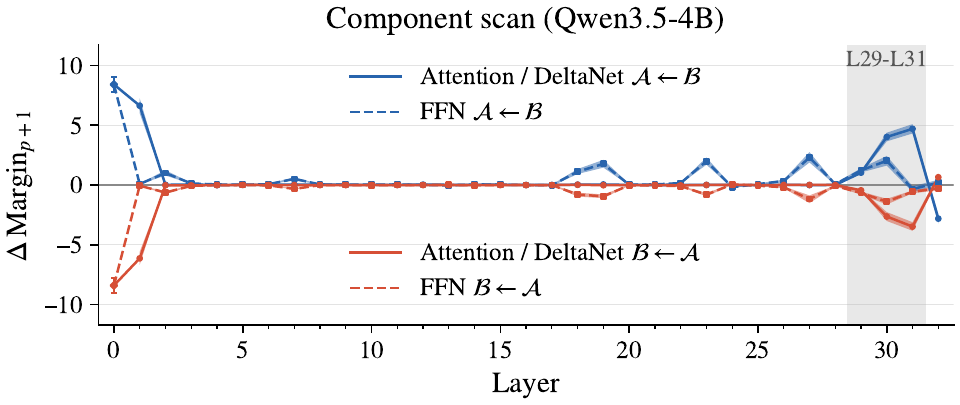}
    \caption{\textbf{Component scan in Qwen3.5-4B at \(p=3\).}
    Bidirectional \(\mathcal A\leftrightarrow\mathcal B\) patching localizes a late causal effect in the L29--L31 DeltaNet blocks.}
    \label{fig:qwen35_component_scan}
\end{figure}

\paragraph{Layer localization.}
Figure~\ref{fig:qwen35_component_scan} shows a bidirectional \(\mathcal A\leftrightarrow\mathcal B\) component scan at \(p=3\). 
As $\mathcal A$ and $\mathcal B$ share the same pre-read-back context, their pre-token recurrent and convolution states are identical, isolating the effect of the observed digit.
As in the Transformer models, we observe an early read-in effect followed by a distinct late stage. The latter concentrates in L29--L31 and is much weaker under FFN patching, motivating a direct analysis of the DeltaNet recurrent update.

\paragraph{Digit and context meet in the current-token write.}
Table~\ref{tab:qwen35_deltanet_patch} zooms into L29--L31. For \(\mathcal A\leftrightarrow\mathcal B\), patching the post-update state \(S_t\) changes the next-digit margin by \(+0.907/-0.741\), and patching only the rank-1 write \(W_t\) reproduces essentially the same effect \((+0.907/-0.791)\). Thus, under fixed arithmetic context, the causal effect of changing the read-back digit is carried almost entirely by the current-token write.

For \(\mathcal A\leftrightarrow\mathcal C\), the observed digit is held fixed and only arithmetic compatibility changes. Again, patching the post-update state \(S_t\) has a large bidirectional effect \((+8.636/-8.043)\), and patching only the write \(W_t\) nearly reproduces it \((+8.583/-8.076)\). Hence the same current-token write also mediates the compatibility effect. Patching \(\delta_t\) alone already captures most of this late effect, indicating that the update content is the main carrier. 
Finally, patching the pre-token convolution state has essentially no effect for $\mathcal A/\mathcal B$ but nearly reproduces the full $\mathcal A/\mathcal C$ effect, identifying short convolution as the main upstream context path into the write.

\begin{table}[t]
\centering
\small
\setlength{\tabcolsep}{5pt}
\caption{\textbf{Component-level patching in the late DeltaNet region.}
Entries are mean changes in the next-position ground-truth margin. \(\mathcal A\leftrightarrow\mathcal B\) changes the read-back digit under fixed arithmetic context, whereas \(\mathcal A\leftrightarrow\mathcal C\) keeps the observed digit fixed while changing the arithmetic context in which it is interpreted. In both contrasts, the dominant late causal object is the current-token write \(W_t\); short convolution provides its main upstream arithmetic-context input.}
\vspace{0.5em}
\begin{tabular}{lccccc}
\toprule
\textbf{Patched quantity} & \textbf{Layer(s)} & \(\mathbf{\mathcal A\leftarrow \mathcal C}\) & \(\mathbf{\mathcal C\leftarrow \mathcal A}\) & \(\mathbf{\mathcal A\leftarrow \mathcal B}\) & \(\mathbf{\mathcal B\leftarrow \mathcal A}\) \\
\midrule
post-update \(S_t\) & L29 & +1.145 & $-0.382$ & +0.494 & $-0.115$ \\
post-update \(S_t\) & L30 & +3.747 & $-1.890$ & +0.632 & $-0.193$ \\
post-update \(S_t\) & L31 & +4.350 & $-3.146$ & $-0.336$ & $-0.150$ \\
\textbf{post-update \(S_t\)} & \textbf{L29--L31} & \textbf{+8.636} & \textbf{$-8.043$} & \textbf{+0.907} & \textbf{$-0.741$} \\
pre-token \(S_{t-1}\) & L29--L31 & $-0.002$ & $-0.003$ & 0.000 & 0.000 \\
decay term \(\bar S_t\) & L29--L31 & $-0.034$ & $-0.017$ & $-0.001$ & +0.024 \\
rank-1 write \(W_t\) & L29--L31 & \textbf{+8.583} & \textbf{$-8.076$} & \textbf{+0.907} & \textbf{$-0.791$} \\
\(\delta_t\)-only write (recipient \(k_t\), donor \(\delta_t\)) & L29--L31 & \textbf{+7.474} & \textbf{$-6.360$} & \textbf{+0.890} & \textbf{$-0.769$} \\
pre-token conv state & L29--L31 & \textbf{+8.619} & \textbf{$-8.021$} & 0.000 & 0.000 \\
\bottomrule
\end{tabular}
\label{tab:qwen35_deltanet_patch}
\end{table}

We also find that Qwen3.8-27B exhibits the same stage-level organization, with the corresponding late recurrent effect concentrated in L61--L63.

\paragraph{Inference-time correction.}
The recurrent-write analysis above provides an architecture-specific proposal signal for Gated DeltaNet models. Let $d_p$ be the model's greedy digit. Starting from the same prefix state, we tentatively read back the local candidates
$\{d_p-1,d_p,d_p+1\}$.
For each candidate $d$, we compute the ungated DeltaNet innovation
\begin{equation}
\label{eq:eq21}
\epsilon_{l,h}(d)
=
v_{l,h}(d)
-
\bar S_{l,h}(d)^\top k_{l,h}(d),
\end{equation}
and aggregate its energy over the compatibility-sensitive L29--L31 region:
\begin{equation}
E(d)
=
\sum_{l=29}^{31}\sum_h
\left\|
\epsilon_{l,h}(d)
\right\|_2^2 .
\label{eq:qwen35_innovation}
\end{equation}
We use this signal only to propose a local carry alternative,
\begin{equation}
d_{\mathrm{route}}
=
\arg\min_{d\in\{d_p-1,d_p+1\}}
E(d),
\qquad
\mathcal C_p(d_p)
=
\{d_p,d_{\mathrm{route}}\}.
\label{eq:qwen35_route}
\end{equation}
Thus, the DeltaNet proposal selects a direction among the two adjacent carry alternatives rather than deciding whether the original greedy digit is correct.

For each
$d\in\mathcal C_p(d_p)$, we compute the next-position full-vocabulary entropy
$H^{(L)}_{p+1}(d)$ at
$L\in\mathcal L$. Here, $\mathcal L=\{\mathrm{L30},\mathrm{L31},\mathrm{L32}\}$ for Qwen3.5-4B and $\mathcal L=\{\mathrm{L62},\mathrm{L63},\mathrm{L64}\}$ for Qwen3.8-27B\footnote{
The entropy readout window is intentionally shifted one layer downstream from the recurrent region used for mechanism localization (L29--L31 and L61--L63, respectively). The recurrent region identifies where the digit--context interaction is written, whereas correction reads out its downstream consequence on the predictive distribution. We keep the same three-layer width while including the final downstream layer.}.
We replace the greedy digit only when the proposed route has lower entropy at all three layers:
\begin{equation}
\widetilde d_p
=
\begin{cases}
d_{\mathrm{route}},
&
H^{(L)}_{p+1}(d_{\mathrm{route}})
<
H^{(L)}_{p+1}(d_p),
\quad \forall L\in\mathcal L,
\\[3pt]
d_p,
&
\text{otherwise}.
\end{cases}
\label{eq:qwen35_correction}
\end{equation}
Hence, the recurrent update proposes the locally relevant competing continuation, while downstream uncertainty determines whether to accept it.

\clearpage
\section{Details of Inference-Time Correction}
\label{app:correction}

The correction experiments serve as a functional validation of the identified mechanisms rather than as a deployment-oriented arithmetic system. Their purpose is to test whether routing and post-read-back compatibility signals are behaviorally actionable, so the baseline comparisons should be interpreted as accuracy references rather than equal-compute benchmarks.

\subsection{Evaluation Protocol and Metrics}
\label{app:correction_protocol}
For each model, we select the operand width on a separate calibration set to obtain greedy-decoding question accuracy near 60\%. The width is fixed before correction evaluation, and all methods are evaluated on the same 1,000 held-out questions for that model. Calibration targets approximate baseline difficulty rather than identical test accuracy. Methods generate their own prefixes. Training-free correction acts at $p=1,\ldots,P-2$; the training-required suite acts at all answer positions. All $P$ answer positions are scored, including boundary digits. Decoding stops after $P$ positions or at EOS; non-digit outputs and positions missing after early EOS are counted as incorrect.

Let $y_{ip}$ be the target digit, $o_{ip}$ Original's output, $g^m_{ip}$ method $m$'s current-prefix greedy proposal, and $\widetilde d^m_{ip}$ its committed token. For $T=\sum_iP_i$,
\begin{align}
\mathrm{TokenAcc}(m)&=T^{-1}\sum_{i,p}\mathbf1[\widetilde d^m_{ip}=y_{ip}],\nonumber\\
\mathrm{QuestionAcc}(m)&=N^{-1}\sum_i\mathbf1[\widetilde{\boldsymbol d}^m_i=\boldsymbol y_i],\nonumber\\
\mathrm{ModifiedRate}(m)&=T^{-1}\sum_{i,p}\mathbf1[\widetilde d^m_{ip}\ne g^m_{ip}].
\label{app:eq:correction_metrics}
\end{align}
Repair and preservation are defined relative to Original:
\begin{equation}
\mathrm{TPcorr}(m)=\frac{\sum_{i,p}\mathbf1[o_{ip}\ne y_{ip},\ \widetilde d^m_{ip}=y_{ip}]}{\sum_{i,p}\mathbf1[o_{ip}\ne y_{ip}]},\quad
\mathrm{FPpres}(m)=\frac{\sum_{i,p}\mathbf1[o_{ip}=y_{ip},\ \widetilde d^m_{ip}=y_{ip}]}{\sum_{i,p}\mathbf1[o_{ip}=y_{ip}]}.
\label{app:eq:repair_preservation}
\end{equation}
These rates include downstream effects of changed prefixes; modified rate counts only local changes to the current proposal.

\subsection{Directional Selection and Entropy Acceptance}
\label{app:correction_algorithm}
Table~\ref{tab:app_model_policies} lists the fixed direction signals and entropy layers. Candidate selection uses no ground-truth digits or carries. Write $[d]_{10}=d\bmod10$ and define
\begin{equation}
\mathcal N_p=\{[g_p-1]_{10},g_p,[g_p+1]_{10}\}.
\label{app:eq:neighbors}
\end{equation}

\begin{table}[htbp]
\centering\small\setlength{\tabcolsep}{4pt}
\vspace{-1.5em}
\caption{\textbf{Direction signals and entropy readout layers}. Head assignments use a three-candidate fallback when unresolved; recurrent selection always supplies one neighbor.}
\vspace{0.5em}
\label{tab:app_model_policies}
\begin{tabular}{p{0.32\linewidth}p{0.40\linewidth}l}
\toprule Model & Direction signal & Entropy layers\\\midrule
Qwen3-4B-Instruct-2507 & Low L34H24; high L34H27 & L34--L36\\
Qwen3-30B-A3B-Instruct-2507 & Low L47H3; high L47H5 & L47--L48\\\midrule
Qwen3.5-4B & Recurrent innovation, L29--L31 & L30--L32\\
Qwen3.8-27B & Recurrent innovation, L61--L63 & L62--L64\\\midrule
Gemma-3-4B-IT & Low L31H5; high L31H4 & L29--L32\\\bottomrule
\end{tabular}
\end{table}

\paragraph{Head-based selection.}
Each head selects its highest-scoring digit in $\mathcal N_p$, breaking ties by digit value. If exactly one head selects $g_p$, its identity sets $R_p$; otherwise $R_p=\bot$. A low assignment suggests under-carry and a $+1$ alternative; a high assignment suggests over-carry and a $-1$ alternative:
\begin{equation}
\mathcal C_p=
\begin{cases}
\{g_p,[g_p+1]_{10}\},&R_p=\mathrm{low},\\
\{g_p,[g_p-1]_{10}\},&R_p=\mathrm{high},\\
\mathcal N_p,&R_p=\bot.
\end{cases}
\label{app:eq:candidates}
\end{equation}
The direction does not depend on the other head's preferred digit. Scores are compared within each head, including when the two heads lie at different layers.

\paragraph{Recurrent selection.}
\label{app:recurrent_correction}
For Qwen3.5 and Qwen3.8, read each candidate from the same prefix and aggregate recurrent innovation (Eq.~\eqref{eq:eq21}) over the layers $\mathcal R_m$ in Table~\ref{tab:app_model_policies}:
\begin{equation}
E_p(d)=\sum_{\ell\in\mathcal R_m,h}\|\epsilon_{\ell h,p}(d)\|_2^2.
\label{app:eq:innovation_energy}
\end{equation}
Qwen3.5 reconstructs innovation as $\delta/\max(\beta,10^{-8})$; Qwen3.8 captures $v-\bar S^{\top}k$ directly. Choose the lower-energy neighbor, with ties favoring $-1$:
\begin{equation}
\sigma_p=\arg\min_{\sigma\in\{-1,+1\}}\big(E_p([g_p+\sigma]_{10}),\sigma\big),
\qquad \mathcal C_p=\{g_p,[g_p+\sigma_p]_{10}\}.
\label{app:eq:forced_pair}
\end{equation}

\paragraph{Entropy acceptance.}
Apply the model's final normalization and output transformation to each intermediate read-back state; use final logits directly at the last layer. For the resulting full-vocabulary distribution,
\begin{equation}
H_{p+1}^{(\ell)}(d)=-\sum_{v\in\mathcal V}\pi_{p+1}^{(\ell)}(v\mid d)\log\pi_{p+1}^{(\ell)}(v\mid d).
\label{app:eq:entropy}
\end{equation}
Head routing accepts a common entropy minimizer over $\mathcal C_p$ only if all readout layers agree, breaking ties by digit value. Recurrent correction accepts its neighbor only if its entropy is strictly lower at every layer. Otherwise, retain $g_p$.

\paragraph{Entropy-only.}
\label{app:correction_results}
This baseline uses all three candidates in $\mathcal N_p$ without direction signals. All layers must agree on the minimum-entropy candidate; exact ties favor $g_p$, then $[g_p-1]_{10}$, then $[g_p+1]_{10}$.

Algorithm~\ref{alg:app_correction} summarizes cached route decoding. Every eligible position uses three independent read-backs. The current training-required and Entropy-only suite instead recomputes the full prefix with caching disabled and appends only the selected token.

\newcounter{appalgorithm}
\begin{figure}[htbp]
\centering\begin{minipage}{\linewidth}
\refstepcounter{appalgorithm}\label{alg:app_correction}
\hrule height 0.8pt\vspace{3pt}
\textbf{Algorithm \theappalgorithm}\quad Cached route selection and entropy correction
\vspace{3pt}\hrule height 0.4pt\vspace{5pt}
\begingroup\small\raggedright
\setlength{\parindent}{0pt}\setlength{\parskip}{1pt}
\def\AppAlgLine#1#2{\noindent\hspace*{#1em}#2\par}
\textbf{Input:} model $M_\theta$, prompt $X$, length $P$, policy $\tau$, configured layers and heads.\par
\AppAlgLine{0}{$(\kappa,z)\gets\operatorname{Prefill}_\theta(X)$; $\widetilde{\boldsymbol d}\gets()$}
\AppAlgLine{0}{\textbf{for} $p=0,\ldots,P-1$ \textbf{do}}
\AppAlgLine{1}{$g\gets\arg\max z$; $\widetilde d\gets g$}
\AppAlgLine{1}{\textbf{if} $1\le p\le P-2$ and $g$ and its predecessor are digits \textbf{then}}
\AppAlgLine{2}{$\mathcal N\gets\{[g-1]_{10},g,[g+1]_{10}\}$}
\AppAlgLine{2}{\textbf{for each} $d\in\mathcal N$ \textbf{do}}
\AppAlgLine{3}{$(\kappa^{(d)},z^{(d)},s^{(d)})\gets\operatorname{Read}_\theta(\operatorname{Clone}(\kappa),d)$}
\AppAlgLine{3}{$H_\ell(d)\gets\operatorname{Entropy}_\ell(s^{(d)})$, $\ell\in\mathcal L$}
\AppAlgLine{2}{\textbf{end for}}
\AppAlgLine{2}{\textbf{if} $\tau=\mathrm{head}$ \textbf{then}}
\AppAlgLine{3}{$\mathcal C\gets\operatorname{HeadCandidates}(g,s)$\quad (Eq.~\eqref{app:eq:candidates})}
\AppAlgLine{3}{$w_\ell\gets\arg\min_{d\in\mathcal C}(H_\ell(d),d)$, $\ell\in\mathcal L$}
\AppAlgLine{3}{\textbf{if} all $w_\ell$ agree \textbf{then} $\widetilde d\gets w_\ell$}
\AppAlgLine{2}{\textbf{else}}
\AppAlgLine{3}{$d'\gets[g+\sigma_p]_{10}$\quad (Eq.~\eqref{app:eq:forced_pair})}
\AppAlgLine{3}{\textbf{if} $\forall\ell:\ H_\ell(d')<H_\ell(g)$ \textbf{then} $\widetilde d\gets d'$}
\AppAlgLine{2}{\textbf{end if}}
\AppAlgLine{2}{$(\kappa,z)\gets(\kappa^{(\widetilde d)},z^{(\widetilde d)})$}
\AppAlgLine{1}{\textbf{else} $(\kappa,z)\gets\operatorname{Read}_\theta(\kappa,g)$}
\AppAlgLine{1}{\textbf{end if}}
\AppAlgLine{1}{$\widetilde{\boldsymbol d}\gets\widetilde{\boldsymbol d}\mathbin{\|}(\widetilde d)$}
\AppAlgLine{0}{\textbf{end for};\quad \textbf{return} $\widetilde{\boldsymbol d}$}
\endgroup\vspace{4pt}\hrule height 0.8pt
\end{minipage}\end{figure}

\subsection{Probe Training and Training-required Baselines}
\label{app:correction_baselines}
The cross-model suite uses 4,000 training and 1,000 validation questions from the original generation protocol, separate from the frozen test set and mechanism cohorts. Target-state, raw-sum, carry, and linear probes retain correct positions and the first error per natural trajectory; next-state probes use all positions, including a final-digit read-back. MLPs use hidden widths 512/128, ReLU, dropout 0.2, and Adam ($10^{-3}$; batch size 512), with at most 100 epochs and validation patience eight. Classification uses cross-entropy and carry regression uses squared error. The main-model panel retains its reference-run results.

\paragraph{Original.}
Original uses full-vocabulary greedy decoding.

\paragraph{Re-prompting.}
 For re-prompting, a target-state MLP disagreement triggers one retry after appending the proposal and ``That step looks incorrect. Let's re-do just this step: \{expression\} = \{prefix\}''. Only the retry's greedy token is committed; the prompt contains no target answer.
 
\paragraph{Steering.}
A ten-class linear probe selects a direction added to the final decoder block's raw residual $h_p$:
\begin{equation}
j_p=\arg\max_j(Wh_p+b)_j,\quad h'_p=h_p+\alpha W_{j_p},\quad
\widetilde t_p=\arg\max_{t\in\mathcal V}\operatorname{Readout}_\theta(h'_p)_t.
\label{app:eq:probe_steering}
\end{equation}
Only the last input token is edited; readout uses the model's native final normalization and logit transformations. Select $\alpha\in\{0,0.25,0.5,1,2,4,8,16\}$ on validation natural states by question accuracy, then token accuracy, then smaller gain. 

\paragraph{Target-state probe.}
The target-state MLP replaces the proposal with its argmax from the final normalized pre-digit state. 

\paragraph{Dual-stream probe.}
The dual-stream method of \citet{wen2026shape} combines raw-column residue and carry-potential probes, with validation-selected layers and consistency tolerance $\delta=0.1$.

\paragraph{Next-state probe.}
An MLP is trained to predict the ground-truth target digit from the final normalized state after reading back the model's proposed digit. At inference, we read back the greedy proposal $d_p$ once and directly select $\tilde d_p = \arg\max_{k\in\{0,\ldots,9\}} q_p(k\mid d_p)$.
We commit $\tilde d_p$ and continue decoding from the corrected prefix, updating the cache accordingly if the digit changes.

\subsection{Results and Layer Ablation}
\label{app:cross_correction}
\label{app:correction_ablations}
Table~\ref{tab:app_cross_correction} reports the five-model comparison. Route+Entropy uses head identity; Recurrent+Entropy uses recurrent innovation. On the main model, routing improves over Entropy by 3.8 question-accuracy points. Table~\ref{tab:app_layer_ablation} reports the separate readout-layer ablation: L36 outperforms L33 and L34 alone, while adding L33 to L34/L35/L36 reduces question accuracy from 81.7\% to 78.3\%.

\begin{table}[htbp]
\centering
\small
\setlength{\tabcolsep}{5pt}
\caption{\textbf{Main-model Route+Entropy readout-layer ablation on 1,000 questions}. All metrics are percentages.}
\label{tab:app_layer_ablation}
\begin{tabular}{lrrrr}
\toprule
Readout layers & Token Acc. & Question Acc. & TP corr. & FP pres. \\
\midrule
Original          & 92.07 & 60.9 & --    & --    \\
\midrule
L33               & 71.80 & 4.8  & 52.75 & 73.44 \\
L34               & 89.66 & 40.9 & 69.04 & 91.44 \\
L35               & 94.45 & 71.2 & 69.15 & 96.62 \\
L34/L35           & 95.44 & 75.1 & 70.07 & 97.62 \\
L36               & 96.38 & 80.4 & 67.55 & 98.86 \\
L34/L36           & 96.40 & 81.5 & 67.43 & 98.89 \\
L35/L36           & 96.56 & 81.4 & 67.32 & 99.08 \\
L34/L35/L36       & \textbf{96.57} & \textbf{81.7} & 63.30 & 99.44 \\
L33/L34/L35/L36   & 96.09 & 78.3 & 57.11 & 99.45 \\
\bottomrule
\end{tabular}
\end{table}

\begin{table}[p]
\centering\small
\setlength{\tabcolsep}{4pt}
\renewcommand{\arraystretch}{1.08}
\vspace{-2em}
\caption{Performance across correction methods. Each task adds three equal-width integers; W and P denote operand width and answer length. All metrics are percentages; Mod.\ is modified rate. Training-free methods act at $1,\ldots,P-2$; the current training-required suite acts at all answer positions. All $P$ positions are scored. Dashes denote unreported or inapplicable values. Boldface follows the reported within-group accuracy comparisons.}
\vspace{0.5em}
\label{tab:app_cross_correction}
\begin{tabular}{lrrrrr}
\toprule
Method & Token Acc. & Question Acc. & Mod. & TP corr. & FP pres.\\
\midrule
\multicolumn{6}{l}{\textit{Qwen3-4B-Instruct-2507; W=10, P=11; three operands}}\\
\midrule
Original & 92.07 & 60.9 & -- & -- & --\\
\addlinespace[3pt]
Re-prompting & 92.17 & 61.4 & 0.13 & 1.49 & 99.98\\
Steering & 95.50 & 63.5 & 0.35 & 45.53 & 99.80\\
Target-state probe & 96.09 & 66.4 & 4.49 & 54.13 & 99.70\\

Dual-stream probe & 93.71 & 59.3 & 3.55 & 32.68 & 98.96\\

Next-state probe & \textbf{97.96} & \textbf{84.4} & 4.15 & 80.28 & 99.49\\
\addlinespace[3pt]
Entropy & 95.82 & 77.9 & 4.29 & 50.46 & 99.72\\
Route+Entropy & \textbf{96.57} & \textbf{81.7} & 4.57 & 63.30 & 99.44\\

\midrule
\multicolumn{6}{l}{\textit{Qwen3-30B-A3B-Instruct-2507; W=20, P=21; three operands}}\\
\midrule
Original & 94.50 & 54.8 & -- & -- & --\\
\addlinespace[3pt]
Re-prompting & 94.63 & 56.3 & 0.10 & 3.90 & 99.91\\
Steering & 94.66 & 54.4 & 0.22 & 5.19 & 99.87\\
Target-state probe & 96.27 & 55.8 & 2.72 & 49.18 & 99.01\\
Dual-stream probe & 96.20 & 54.7 & 2.11 & 39.65 & 99.49\\
Next-state probe & \textbf{99.09} & \textbf{86.2} & 2.95 & 89.44 & 99.65\\
\addlinespace[3pt]
Entropy-only & \textbf{99.24} & 87.6 & 2.84 & 90.30 & 99.76\\
Route+Entropy & 99.17 & \textbf{88.0} & 2.82 & 89.96 & 99.71\\

\midrule
\multicolumn{6}{l}{\textit{Qwen3.5-4B; W=15, P=16; three operands}}\\
\midrule
Original & 93.17 & 63.5 & -- & -- & --\\
\addlinespace[3pt]
Re-prompting & 93.64 & 65.3 & 0.12 & 7.78 & 99.93\\
Steering & 95.21 & 63.8 & 2.74 & 46.66 & 98.77\\
Target-state probe & 95.69 & 65.6 & 2.98 & 52.70 & 98.84\\
Dual-stream probe & 95.21 & 62.6 & 2.76 & 44.10 & 98.96\\
Next-state probe & \textbf{97.54} & \textbf{81.3}
                 & 2.79 & 72.92 & 99.34\\
\addlinespace[3pt]
Entropy-only & 96.50 & 77.8 & 1.70 & 52.88 & 99.70\\
Recurrent+Entropy & \textbf{96.61} & \textbf{77.9} & 1.84 & 55.17 & 99.65\\

\midrule
\multicolumn{6}{l}{\textit{Qwen3.8-27B; W=24, P=25; three operands}}\\
\midrule
Original & 92.30 & 68.8 & -- & -- & --\\
\addlinespace[3pt]
Re-prompting &92.36 & 68.4 & 0.02 & 0.99 & 99.98\\
Steering & 92.28 & 68.5 & 0.06 & 0.21 & 99.96 \\
Target-state probe & 95.69 & 69.2 & 2.01 & 53.30 & 99.23\\
Dual-stream probe & 91.19 & 29.3 & 6.98 & 56.00 & 94.13\\
Next-state probe & \textbf{96.40} & \textbf{82.0} & 2.16 & 61.66 & 99.30\\
\addlinespace[3pt]
Entropy-only & 94.76 & 81.9 & 1.35 & 37.45 & 99.54\\
Recurrent+Entropy & \textbf{94.77} & \textbf{81.9} & 1.32 & 35.43 & 99.72\\

\midrule
\multicolumn{6}{l}{\textit{Gemma-3-4B-IT; W=8, P=9; three operands}}\\
\midrule
Original & 81.20 & 55.9 & -- & -- & --\\
\addlinespace[3pt]
Re-prompting & 81.72 & 56.8 & 0.26 & 2.90 & 99.97\\
Steering & 81.20 & 55.9 & 0.00 & 0.00 & 100.00\\
Target-state probe & 90.68 & 61.8 & 6.20 & 58.27 & 98.18\\
Dual-stream probe & 82.27 & 39.4 & 17.41 & 67.79 & 85.62\\
Next-state probe & \textbf{95.76} & \textbf{78.2}
                 & 5.88 & 81.32 & 99.10\\
\addlinespace[3pt]
Entropy-only & 92.47 & 70.3 & 5.60 & 69.44 & 97.80\\
Route+Entropy & \textbf{94.71} & \textbf{78.2}
              & 5.93 & 78.19 & 98.54\\
\bottomrule

\end{tabular}
\end{table}

\section[Head-Level Localization and Carry Representation at L24]{
     {
        Head-Level Localization and Carry Representation at L24
    }
}
\label{app:l24_head_localization}

{ 
We further examine which attention heads within L24 contribute to carry-sensitive target-digit generation. Following the steering protocol in Eq.~\eqref{eq:steering} with $\lambda=0.5$, we progressively intervene on H5, H29, and H30. As shown in Figure~\ref{fig:l24_head_carry}(a), H5 alone produces a substantial effect, adding H29 strengthens the intervention, and jointly steering H5, H29, and H30 nearly reproduces the full L24 attention effect for both first-error rescue ($\mathcal D_p^{\mathrm{FE}}$) and correct-control induction ($\mathcal D_p^{\mathrm{CC}}$).

To characterize the information carried by these heads, we apply PCA to the sum of their residual contributions after output projection. Figure~\ref{fig:l24_head_carry}(b) reveals a representation organized by the incoming carry $c_p\in\{0,1,2\}$. Correct donor states exhibit clearer separation across carry values, whereas incorrect first-error receiver states tend to lie near the boundaries between adjacent carry groups. This geometry suggests that the three heads jointly encode carry-related information relevant to target-digit generation.

\begin{figure}[h]
    \centering
    \includegraphics[width=\linewidth]{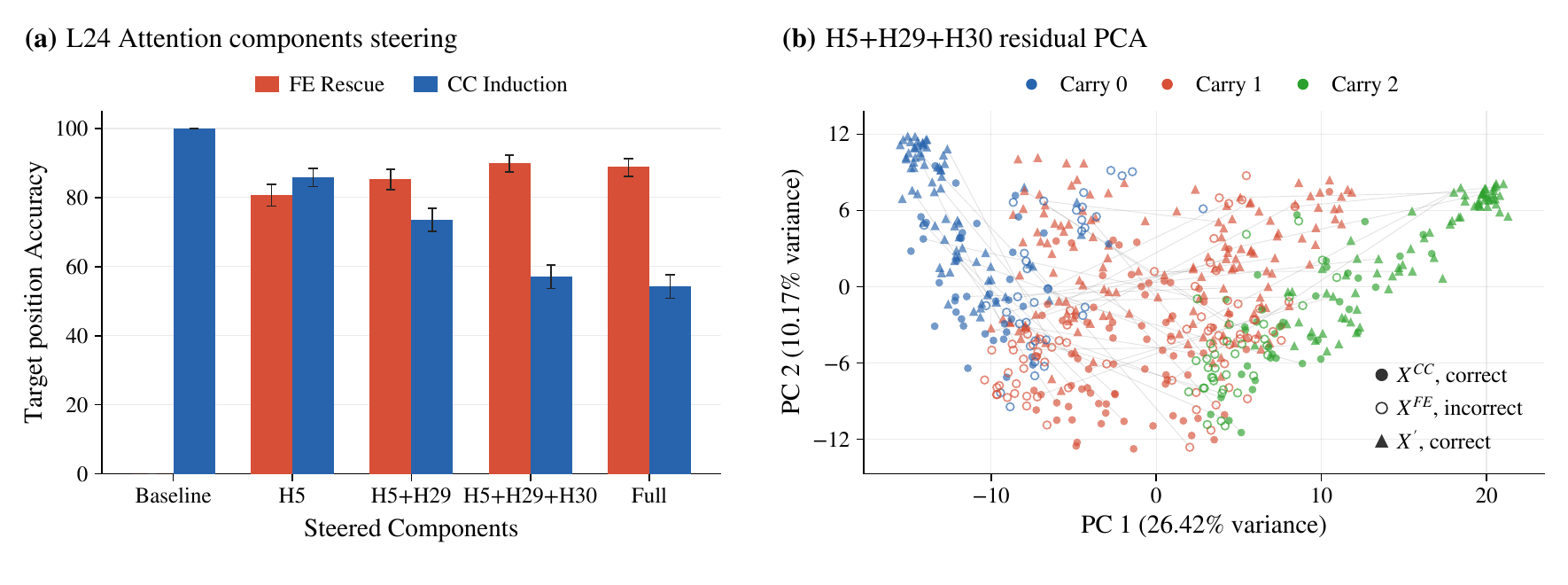}
    \newfigcaption
    { 
    \textbf{L24 head localization and carry-structured representation.}
    (\textbf{a}) Steering selected L24 attention heads for first-error rescue and correct-control induction at $\lambda=0.5$. Jointly steering H5, H29, and H30 nearly reproduces the full L24 attention effect.
    (\textbf{b}) PCA of the summed residual contributions of H5, H29, and H30 after output projection, using balanced paired receiver--donor samples across four carry transitions. Colors indicate the incoming carry (0/1/2); circles and triangles denote receiver and donor states, respectively, while filled and open markers indicate correct and incorrect target-position predictions. Correct donors exhibit clearer carry-dependent organization, whereas incorrect first-error receivers concentrate near adjacent-carry boundaries.
    }
    {fig:l24_head_carry}
\end{figure}

We additionally find that these heads aggregate value (V) information from lower-order operand positions: replacing only these V contents nearly reproduces the full three-head steering effect. H5, H29, and H30 also remain the three most influential heads across two-, three-, and four-operand addition, although their relative rankings vary, arguing against a simple one-head-per-operand correspondence.
\par}

\section[Continuous Carry Preferences and Routing Consistency]{
     {
        Continuous Carry Preferences and Routing Consistency
    }
}
\label{app:relative_carry}

{ 
\paragraph{Continuous carry preferences.}
We further examine the context-relative interpretation of L34H24/H27, particularly when the ground-truth incoming carry is $c_p=1$. In this case, carry 1 is the higher alternative in the local $0/1$ pair near $\Phi_p=1$, but the lower alternative in the $1/2$ pair near $\Phi_p=2$. To quantify this transition beyond the categorical assignments in Figure~\ref{fig:routing_heads}, we define a continuous preference score for each head $h\in\{\mathrm{L34H24},\mathrm{L34H27}\}$:
\begin{equation}
\Delta_h
=
\ell_h(d_p)
-
\max\{\ell_h(d_p-1),\ell_h(d_p+1)\},
\label{eq:continuous_routing_preference}
\end{equation}
where $\ell_h(d)$ is the target-edge QK score defined in Eq.~\eqref{eq:route_argmax}. A positive $\Delta_h$ indicates that head $h$ prefers the supplied digit over its two neighboring candidates.

As shown in Figure~\ref{fig:continuous_carry_preference}, naturally correct samples with $c_p=1$ exhibit a smooth transition from H27 preference near $\Phi_p=1$ to H24 preference near $\Phi_p=2$. Under-carry first errors preferentially activate H24, whereas over-carry first errors favor H27. These results support the interpretation that H24/H27 encode context-dependent lower-/higher-carry alternatives rather than fixed absolute carry values.

\paragraph{Routing consistency.}
We further quantify the head-switch pattern in Figure~\ref{fig:routing_heads} over the 800 first-error triplets at $p=1$. A case is considered resolved when its supplied digit belongs to the local argmax set of exactly one of H24/H27 under Eq.~\eqref{eq:route_argmax}; a switch requires both cases to be resolved and assigned to different heads.

For $\mathcal{A}\rightarrow\mathcal{B}$, 767/800 pairs (95.88\%) switch heads, corresponding to all 767 pairs with resolved assignments. For $\mathcal{A}\rightarrow\mathcal{C}$, 563/800 pairs (70.38\%) switch heads, accounting for 563/664 (84.79\%) of pairs with both assignments resolved. Thus, digit replacement produces highly consistent head switching, while changing the arithmetic context alone also frequently redirects routing, albeit with lower coverage.
\par}

\begin{figure}[t]
    \centering
    \includegraphics[width=\linewidth]{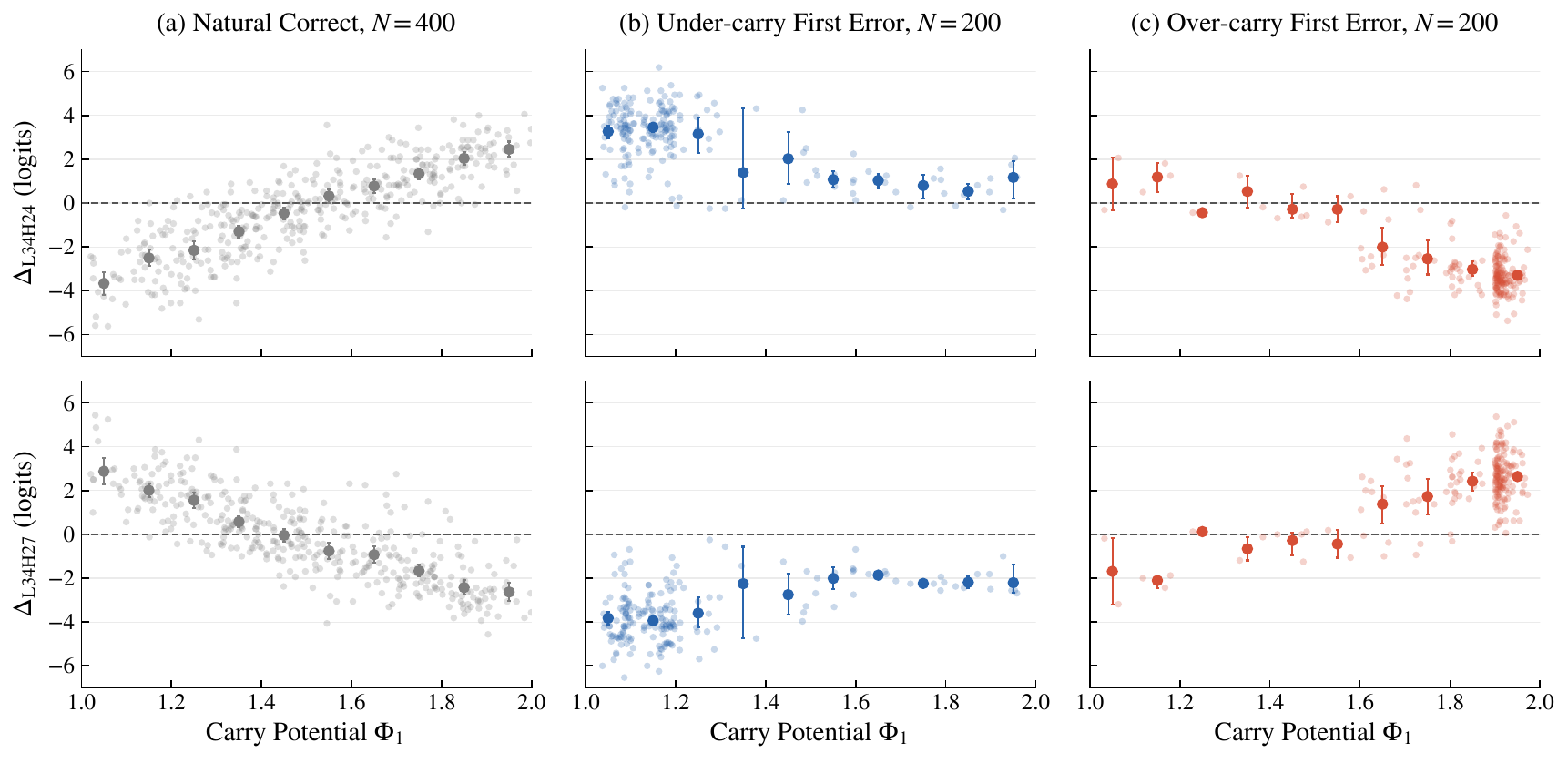}
    \newfigcaption
    { 
    \textbf{Continuous routing preferences for $c_p=1$.}
    For each head $h\in\{\mathrm{L34H24},\mathrm{L34H27}\}$, we measure the preference for the supplied digit relative to its neighboring candidates.
    Rows correspond to H24 and H27; columns show naturally correct samples, under-carry first errors, and over-carry first errors.
    Faint points represent individual samples, while larger points show binned means with 95\% bootstrap confidence intervals.
    Correct samples exhibit a smooth transition from H27 preference near $\Phi_p=1$ to H24 preference near $\Phi_p=2$, supporting context-relative carry routing.
    }
    {fig:continuous_carry_preference}
\end{figure}

\section[Generalization Across Arithmetic Operations]{
     {
        Generalization Across Arithmetic Operations
    }
}
\label{app:cross_operation}

{ 
We investigate whether the carry-routing mechanism identified in addition extends to subtraction and multiplication. Using the same bidirectional $\mathcal{A}/\mathcal{B}$ head-patching protocol as in Section~\ref{sec:routing}, we scan all 36 layers and 32 attention heads of Qwen3-4B across three arithmetic tasks: addition of three 10-digit integers, subtraction of a 19-digit integer from a 20-digit integer, and multiplication of two 3-digit integers. Figure~\ref{fig:cross_operation_heads} shows that, excluding the early digit-transfer head L1H22, L34H24/H27 remain the two most influential heads in subtraction, as in addition, and rank second and third in multiplication.
\par}

\begin{figure}[t]
    \centering
    \includegraphics[width=\linewidth]{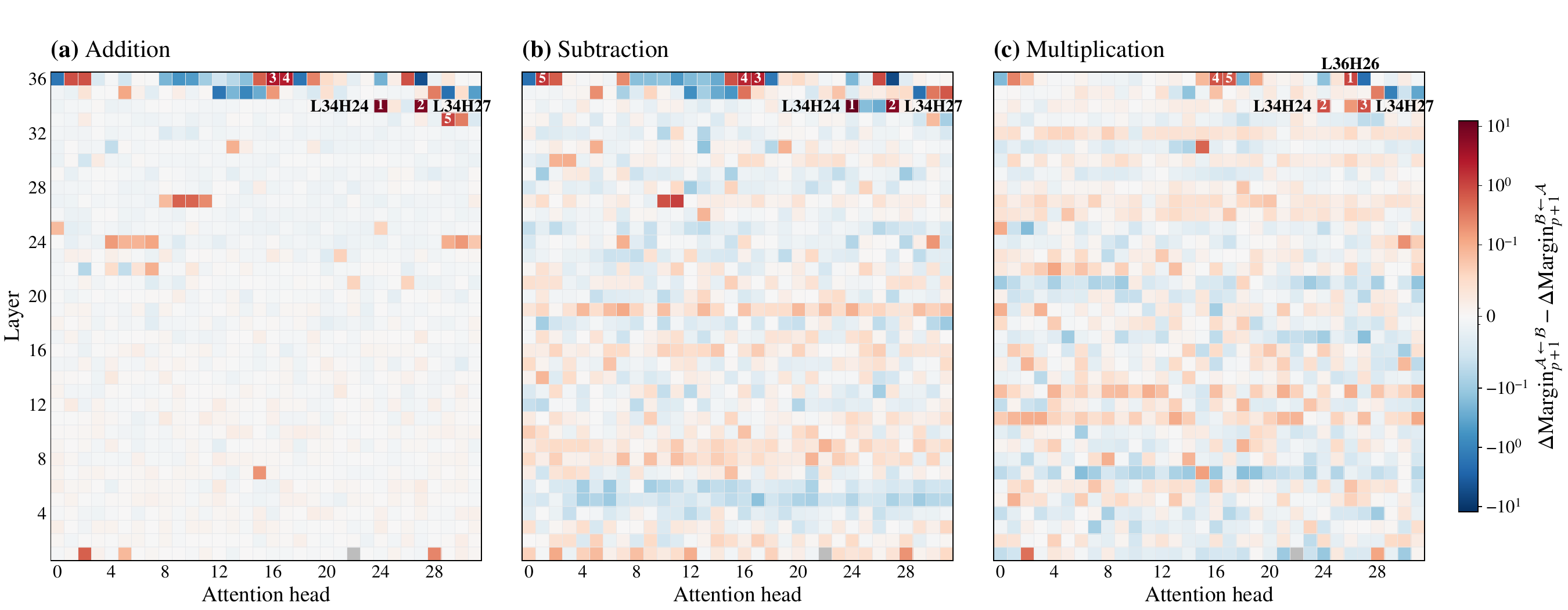}
    \newfigcaption
    { 
    \textbf{Cross-operation localization of routing heads.}
    Bidirectional head-output patching across all 36 layers and 32 heads for
    (\textbf{a}) addition of three 10-digit integers,
    (\textbf{b}) subtraction of a 19-digit integer from a 20-digit integer, and
    (\textbf{c}) multiplication of two 3-digit integers.
    Colors indicate
    $\Delta\mathrm{Margin}_{p+1}^{\mathcal{A}\leftarrow\mathcal{B}}
    -\Delta\mathrm{Margin}_{p+1}^{\mathcal{B}\leftarrow\mathcal{A}}$
    on a shared symmetric-log scale.
    }
    {fig:cross_operation_heads}
\end{figure}

{ 
We further test the causal contribution of the same two L34H24/H27 target QK edges using the $\mathcal{A}/\mathcal{B}$ read-back contrast and the intervention in Eq.~\eqref{eq:target_edge}. As shown in Table~\ref{tab:cross_operation_routing}, subtraction exhibits strong transfer: patching only these two edges raises next-digit accuracy from 17.0\% to 97.0\%, nearly reproducing full L34 attention-pattern patching, with 95.5\% of cases switching between resolved head assignments. In contrast, multiplication exhibits substantially weaker effects, with patched accuracy increasing only from 40.5\% to 44.5\% and a head-switch rate of 29.0\%. We additionally identify L36H26 in multiplication, which appears to relay contextualized next-digit prediction information through its self-position V content rather than selecting carry routes through target QK interactions. These results suggest that the identified routing mechanism transfers strongly to subtraction but plays a more limited role in multiplication.
\par}

\begin{table}[t]
    \centering
    \small
    \setlength{\tabcolsep}{4pt}
    \newtabcaption
    { 
    \textbf{Cross-operation routing effects.}
    We patch only the L34H24/H27 target QK scores.
    Patched accuracy refers to $\mathcal{A}\leftarrow\mathcal{B}$.
    Margin changes are in logits.
    Head switch denotes distinct resolved H24/H27 assignments under Eq.~\eqref{eq:route_argmax}.
    }
    {tab:cross_operation_routing}
    \vspace{0.5em}
    \resizebox{\linewidth}{!}{%
    \begin{tabular}{lccccc}
        \toprule
        Task
        & Next Acc. $\mathcal{A}/\mathcal{B}$
        & Patched Acc.
        & $\Delta M^{\mathcal{A}\leftarrow\mathcal{B}}$
        & $\Delta M^{\mathcal{B}\leftarrow\mathcal{A}}$
        & Head Switch \\
        \midrule
        Addition
        & 42.25\% / 98.50\%
        & 98.50\%
        & +16.05
        & $-10.12$
        & 96.50\% \\
        Subtraction
        & 17.0\% / 100.0\%
        & 97.0\%
        & +19.93
        & $-13.52$
        & 95.5\% \\
        Multiplication
        & 40.5\% / 64.0\%
        & 44.5\%
        & +1.65
        & $-0.64$
        & 29.0\% \\
        \bottomrule
    \end{tabular}%
    }
    \vspace{-1em}
\end{table}

\end{document}